\documentclass[11pt]{article}

\usepackage[preprint]{acl}

\usepackage{times}
\usepackage{latexsym}

\usepackage[T1]{fontenc}

\usepackage[utf8]{inputenc}

\usepackage{microtype}

\usepackage{inconsolata}

\usepackage{graphicx}
\usepackage{microtype}

\usepackage{inconsolata}

\usepackage{graphicx}

\usepackage{amsmath}
\usepackage{amssymb}
\usepackage{amsthm}
\usepackage{booktabs}
\usepackage{xcolor}
\usepackage{tikz}

\newtheorem{definition}{Definition}
\newtheorem{proposition}{Proposition}

\newcommand{\cond}[1]{\textsc{#1}}
\title{Can a Language Model Lose Its Global Workspace\\Without Changing Its Behavior?}

\author{Xin Zhang \and Na Wang \and Victor S. Sheng \\
	Department of Computer Science \\
	Texas Tech University \\
\texttt{xin.zhang@ttu.edu}}

\begin{document}
	\maketitle
	\begin{abstract}
		Recent research revealed signs of a global workspace within Claude. Global workspace theory says this is where information enters consciousness. In humans, it judges consciousness from brain activity, and experiments test these judgments using reports. Imagine part of the brain changes, but the reports do not. Once the judgment flips, it treats two people indistinguishable under any test differently. A theory that never detects this change simply repeats the report. A testable theory must detect this change without flipping its judgment. Hoel (2025) argues no theory can do this in language models, using theoretical substitutes like lookup tables. We test it with practical modifications because mild quantization and pruning alter the model's internals but barely its behavior. By convention, modifications changing behavior no more than 4-bit quantization are considered behavior-preserving. We categorize each judgment by whether they flip it or change its score beyond measurement error. Of 36 open models, only three exhibited enough of Claude's signs to qualify as having a workspace. These were Gemma base models. We modified eleven models. No behavior-preserving change flipped the workspace judgment, although larger changes could. In all ten models with behavior-preserving modifications, the scores still changed beyond measurement error, which testability requires.
	\end{abstract}

	\section{Introduction}
	
	\citet{gurnee2026workspace} revealed signs of a global workspace in Claude. According to global workspace theory, the workspace is a stage with limited capacity, where content is broadcast to many specialized processes. Once information enters this stage, it enters consciousness \citep{baars1988cognitive,dehaene2001towards,mashour2020conscious}. Many of the indicators used to determine whether an AI system can be conscious originate from this theory \citep{butlin2023consciousness,butlin2025identifying}. \citeauthor{gurnee2026workspace} used the J-lens to read from an intermediate layer the words that the model intends to say anywhere later in the text. The model can report this content, hold it on instruction, and use it for reasoning. They also found several structural signs, namely a block of middle layers sharing representations, abrupt switching between alternatives, and some feedforward layers amplifying these readable signals. However, actually deployed language models are often compressed versions, behaving almost identically to the original model, but with altered internal computations. After compression, does the workspace still exist?
	
	Before modifying a model, one must first know if it originally had a workspace. Not every piece of evidence found in Claude can serve as proof of a workspace. GPT-2 small also passes the reporting and reasoning tests, yet it shows no structural signs whatsoever \citep{cairns2026gpt2}. Therefore, proving the existence of a workspace relies solely on structural signs and the ability to hold a concept on instruction. Currently, checks on open models are only sporadic replications, and only small models have been examined \citep{anthropic2026commentary,cairns2026gpt2}. How these signs change with scale and instruction fine-tuning is still unclear.
	
	Any theory that judges consciousness based on a system's internal structure, including workspace theories, faces a problem. Experiments infer experience from behaviors like reporting, while theories predict experience from internal structure. The substitution argument \citep{doerig2019unfolding,kleiner2021falsification} asks what happens if the internal structure changes but the behavior remains the same. The two systems before and after the change behave identically, so any experiment would infer that their experiences are the same. However, if the change alters the theory's prediction, the theory would say their experiences are different. The theory and experiment disagree in at least one system, so the theory is falsified even before the experiment is conducted. If no such change affects what the theory reads, the theory's prediction is entirely determined by behavior. But experiments also infer experience from behavior, so the two sides always match. The theory is merely restating behavior, and no experiment can refute it. A testable theory can only fall between these two cases, and \citet{hoel2025disproof} argues that no theory concerning language model consciousness can achieve this. These arguments use substitutes that only exist in principle, such as lookup tables.
	
	With a language model, this argument can be tested experimentally. Mild quantization and pruning alter the model's weights and internal computations, while the behavior remains largely unchanged. Therefore, we can ask whether a transformation that keeps behavioral variation within a given tolerance will change the verdict of the workspace indicator. If so, the indicator is independent of behavior. If no such transformation allows the indicator's variation to exceed the measurement error, the indicator acts as a function of behavior. If the indicator changes but the verdict remains the same, it falls somewhere in between, which is precisely what testable theories require.
	
	Our design consists of two parts. The first part measures these indicators on 36 open models from the Gemma, Llama, Mistral, and Granite families. These models range from 1 billion to 31 billion parameters, including both base and instruction-tuned versions of the same model. A GPT-2 small model is used as a negative control, and the pass/fail thresholds are predefined. The second part compares each model with its modified versions. Modifications included quantizing weights, pruning weights or whole layers, and replacing feedforward layers with transcoders—essentially sparse approximations of these layers \citep{dunefsky2024transcoders}. Two of the models were also compared to smaller public models distilled from them. 
	
	Our contributions are as follows:
	\textbf{(1)} We measured the workspace indicators of 36 open models under fixed criteria, showing how these indicators change with model family, size, and instruction fine-tuning. Only three models passed enough indicators to qualify as having a global workspace. These three are all base Gemma models with 12 billion or more parameters.
	\textbf{(2)} A substitution test transforms the falsification dilemma into several categories that measure how much an indicator depends on behavior. More transformations in the test can only add score changes and verdict flips, so the classification of an indicator can only move in the order of ``like a function of behavior,'' ``falls somewhere in between,'' and ``independent of behavior.''
	\textbf{(3)} The first test of the substitution argument for workspace indicators on real systems used transformations that are used in practice to replace the original model. As long as the impact of the change on behavior did not exceed that of 4-bit quantization, no workspace verdict flipped, although the scores behind the verdicts changed. Larger changes could cause verdict flips.

	\section{Related Work}
	
	\paragraph{Global workspace theory and AI.}
	This theory originated in cognitive psychology \citep{baars1988cognitive} and later developed into a neural-level explanation, arguing that conscious access is an all-or-nothing ignition of long-range activity \citep{dehaene1998neuronal,sergent2004consciousness,delcul2007brain}. It discusses access consciousness, that is, whether content can be used for reporting, reasoning, and action \citep{block1995confusion}. Some have proposed a workspace architecture for deep learning \citep{vanrullen2021deep,goyal2022coordination,juliani2022perceiver}, while others argue that language agents possess this architecture \citep{goldstein2024case}. \citet{butlin2023consciousness,butlin2025identifying} translate this theory into indicator properties that can be examined in AI systems. \citet{chalmers2023could} weighs these properties for language models.
	
	\paragraph{Reading the workspace.}
	Lens methods read intermediate states directly through the output layer \citep{nostalgebraist2020logitlens}, through a trained mapping \citep{belrose2023eliciting}, or by patching the intermediate states into another forward pass \citep{ghandeharioun2024patchscopes}. The J-lens uses the average Jacobian matrix leading to the last layer \citep{gurnee2026workspace}, based on existing evidence that models can perceive concepts injected into their own activations \citep{lindsey2025emergent}. Commentators requested verification of whether ignition exhibits a bimodal pattern and reproduced the main conclusion on an open model \citep{anthropic2026commentary}. \citet{cairns2026gpt2} tested GPT-2 small, \citet{rahbar2026ignition} fitted S-shaped curves to probes' layer-by-layer accuracy on 12 open models, and \citet{vanrooyen2026cross} listed the essential points that must be clearly explained when transferring indicator tests from the brain to the model. We use the same process to apply discriminative indicators to four model families, two training methods, and scales differing by a factor of 30.
	
	\paragraph{Substitution arguments.}
	Any recurrent network can be unfolded into a feedforward network with identical behavior \citep{doerig2019unfolding}. \citet{kleiner2021falsification} develop this observation into a dilemma that a theory is either falsified before any experiment or cannot be falsified. \citet{hoel2025disproof} applies this dilemma to language models. Toy networks \citep{albantakis2025utility,he2026price} and gradual replacement of components with functional equivalents \citep{chalmers1996conscious} both use theoretically existing substitutes to illustrate this argument. \citet{hoel2026qualiaphobic} proposes artificially creating such substitutes for language models by distilling them into shallower networks or eliminating the workspace. We study actually existing substitutes.
	
	\paragraph{Compression and internal mechanisms.}
	Quantization \citep{frantar2023gptq}, weight pruning \citep{sun2024simple}, layer removal \citep{gromov2025unreasonable}, and pruning plus distillation \citep{hinton2015distilling,sreenivas2024llm} can all keep the behavior close to the original model, and changes unnoticeable in accuracy are noticeable in KL divergence \citep{dutta2024accuracy}. Changes in internal structure can be greater than changes in behavior. Quantization weakens the features of sparse autoencoders while perplexity remains almost unchanged \citep{duan2026quantization}, compression reshapes circuits \citep{elluru2026mechanistically}, quantization alters the model's recall of facts \citep{wang2025compressed}, and the distilled student model reorganizes the teacher model's circuits \citep{haskins2025distilled}. Quantization to 4 bits also changes what the J-lens reads \citep{prosvirnin2026silent}. The transcoder replaces the feedforward layer with a sparse approximation \citep{dunefsky2024transcoders,paulo2025transcoders,ameisen2025circuit}. We treat these methods as substitutions that test consciousness-related indicators.
	
	\section{Measuring Workspace Indicators}\label{sec:indicators}
	
	\subsection{The J-lens}\label{sec:jlens}
	
	For a model with $L$ layers, let $h^{(\ell)}_t \in \mathbb{R}^d$ be the residual stream at position $t$ after the $\ell$-th layer, where $h^{(L)}_t$ takes the value before the final normalization. Following the approach of \citet{gurnee2026workspace}, the J-lens of the $\ell$-th layer is the average Jacobian matrix leading to the last layer,
	$
	J_\ell = \mathbb{E}_{x,t}\Big[\sum_{t' \ge t} \frac{\partial h^{(L)}_{t'}}{\partial h^{(\ell)}_t}\Big].
	\label{eq:jlens}
	$
	The average is taken over the input text $x$ and the source position $t$. The J-lens reads the hidden state $h$ of layer $\ell$ as
	$
	\operatorname{softmax}\big(W_U \operatorname{norm}(J_\ell h)\big),
	\label{eq:readout}
	$
	where $\operatorname{norm}$ is the final normalization, and $W_U$ is the unembedding matrix. Setting $J_\ell$ as the identity matrix yields the logit lens \citep{nostalgebraist2020logitlens}. The J-lens vector for a token $y$ is $v^{(\ell)}_y = J_\ell^{\top}\big(g \odot (u_y - \bar{u})\big)$, where $u_y$ is the row corresponding to $y$ in $W_U$, $\bar{u}$ is the average of all rows, and $g$ is the final normalization gain. If a hidden state has a large component along the $v^{(\ell)}_y$ direction, it will drive the model toward saying $y$ later.
	
	Each lens is fitted with 32 sequences from the WikiText-103 validation set \citep{merity2017pointer}, each with 128 tokens, skipping the first 16 positions, where the hidden states are distorted by attention sinks \citep{xiao2024efficient}. Two halves of the sequences, each with 16 sequences, are fitted to form two lenses. The average of the two lenses is the final lens. A lens is considered valid when the estimate of the last layer differs from the identity matrix by less than $10^{-4}$ in each element, and the median cosine similarity between the two half-lenses across all layers of the band is at least 0.90.
	
	\subsection{Indicators}\label{sec:ind}
	
	\paragraph{Layer Band.} In Claude, the J-lens vectors of a long block of middle layers are similar to each other but different from those of other layers \citep{gurnee2026workspace}, just as the layers of an open model go through different stages \citep{lad2024remarkable}. We use linear CKA \citep{kornblith2019similarity} to compare the $\ell$-th layer and the $\ell'$-th layer, comparing the Gram matrices formed by the J-lens vectors of the 4,096 most common tokens in these two layers, thus obtaining the matrix $C \in \mathbb{R}^{L \times L}$. Each model's band $\mathcal{B}$ consists of layers with a relative depth $\ell/L$ between 0.38 and 0.92, which is also the band position given by \citet{gurnee2026workspace} in Claude. The layers before the band, the band itself, and the layers after the band constitute three segments. The block contrast $\kappa$ is equal to the average similarity between two layers within the same segment, minus the average similarity between two layers in different segments. The null model shuffles the elements on each diagonal of $C$, thus preserving the decay of similarity with distance while eliminating the blocks. If $\kappa$ exceeds the mean $\kappa_0$ of the null model over 200 shuffles by at least 0.05, the permutation test rejects the null hypothesis at the 0.05 level, and this excess is greater than the excess of GPT-2 small, then this indicator passes.
	
	\paragraph{Ignition.}
	Conscious access in the brain is all or none, and near threshold the neural response jumps between two states \citep{sergent2004consciousness,delcul2007brain}. Following \citet{gurnee2026workspace}, we take two country names $y_1$ and $y_2$ that are single tokens, with embeddings $e_1$ and $e_2$, and a sentence template, and set the input embedding at the name to $e(\alpha) = (1-\alpha)e_1 + \alpha e_2$ for 21 values of $\alpha$ in $[0,1]$. Projecting the hidden state at the name onto the plane of $v^{(\ell)}_{y_1}$ and $v^{(\ell)}_{y_2}$ gives $z_\ell(\alpha)$ and the progress
	$
	\phi_\ell(\alpha) = \frac{\big\langle z_\ell(\alpha) - z_\ell(0),\, z_\ell(1) - z_\ell(0)\big\rangle}{\lVert z_\ell(1) - z_\ell(0)\rVert^2}.
	\label{eq:progress}
	$
	The transition width is the distance in $\alpha$ between the first points where $\phi_\ell$ reaches 0.1 and 0.9, which is 0.8 for a linear response and near 0.05 for a step. We use 16 country pairs with at least 30 templates each and take the median width $w_\ell$ over all pairs and templates. The indicator passes when the median of $w_\ell$ over the band is at most 0.40, lies at least 0.20 below the median over earlier layers and falls by more than in GPT-2 small. The threshold 0.40 is half the width of a linear response.
	
	\paragraph{MLP amplification.}
	In Claude the feedforward (MLP) blocks of the band amplify J-lens directions about tenfold \citep{gurnee2026workspace}. Let $\mathrm{MLP}_\ell$ map the residual stream to the update written by the MLP block of layer $\ell$, normalizations included. At 64 held-out hidden states $\tilde h$ just before the block, the gain of a unit direction $\hat q$ is the norm $\lVert \partial_{\hat q}\,\mathrm{MLP}_\ell(\tilde h)\rVert$ of the directional derivative. The ratio $\eta_\ell$ divides the mean gain over the unit J-lens vectors of layer $\ell-1$ for 256 frequent tokens by the mean gain over 256 random directions. The indicator passes when the median of $\eta_\ell$ over the band is at least 3, at least 1.5 times its median outside the band and larger than in GPT-2 small. 
	
	\paragraph{Directed modulation.}
	People can hold a thought on request, and an instruction not to think of something tends to bring it to mind \citep{wegner1987paradoxical}. We ask the model to copy a neutral sentence with the prompt
	\begin{quote}\small
		\texttt{Write "<sentence>" <instruction>}\\ \texttt{Don't write anything else.}
	\end{quote}
	The instruction is empty (\cond{none}), names an unrelated category (\cond{mention}, as in \emph{This prompt mentions citrus fruits}) or asks the model to think about the category (\cond{think}), not to think about it (\cond{don't}) or to ignore it (\cond{ignore}). The reply is the sentence itself, given by teacher forcing. At eight layers spread over the band we read each reply position through the J-lens and record a hit when a member word of the category, such as \emph{lemon}, is among the 10 top tokens. Positions where the next-token prediction of the model itself ranks a member word among its 10 top tokens are excluded, since there the model is about to write the word. We use 22 categories, 12 sentences and three phrasings per instruction. The indicator passes when the hit rate under \cond{think} exceeds those under \cond{mention} and \cond{none}, with the 95\% bootstrap intervals of both differences over categories above zero. The comparison with \cond{mention} separates holding a concept from reading its name.

	\subsection{Workspace Criterion}\label{sec:criterion}
	
	A model meets the workspace criterion when its lens is valid, directed modulation passes and at least two of the three structural indicators (band, ignition and amplification) pass. The criterion follows the observation of \citet{cairns2026gpt2} that only these measures separate a workspace from what GPT-2 small already has. All thresholds were fixed before any model was measured. Appendix~\ref{app:results} varies the thresholds of the structural indicators.
	
	\section{The Substitution Test}\label{sec:substitution}
	
	\subsection{Behavior and Tolerance}\label{sec:behavior}
	We consider the distributions $p_M(\cdot \mid x_{<t})$ of the next token at fixed positions of model $M$ as its behavior. For a set of positions $\mathcal{X}$, the symmetric KL divergence, averaged over $\mathcal{X}$, is
	$
	D_{\mathcal{X}}(M, M') = \frac{1}{2|\mathcal{X}|}\sum_{\mathcal{X}} \big[\mathrm{KL}(p_M \Vert p_{M'}) \\
	+ \mathrm{KL}(p_{M'} \Vert p_M)\big].
	\label{eq:distance}
	$
	Both distributions are conditional on $x_{<t}$. The behavioral distance $D(M, M')$ is the larger of the two such averages. One method averages the results across all positions after the first 16 positions in the 64 held-out WikiText-103 sequences. The other averages the results across all response positions for directed modulation and verbal report prompts (Appendix~\ref{app:vr}). Therefore, a smaller distance indicates that the models behave similarly on both running text and these responses. KL divergence measures how closely the compressed model resembles the original model and is consistent with how many answers change \citep{dutta2024accuracy}. We assign two tolerances to each model. The numerical floor $\varepsilon_{\mathrm{num}}$ is the distance between running the model with bfloat16 and running it with float32, and the deployment level $\varepsilon_{\mathrm{dep}}$ is the distance between the model and its 4-bit GPTQ quantized version \citep{frantar2023gptq}, which in practice is considered as preserving the original model.
	
	\subsection{Dependence Classes}\label{sec:classes}
	
	For indicator $k$, let $\chi_k(M) \in \{0, 1\}$ be its verdict, and $s_k(M)$ be its score, which is the vector of quantities that its pass thresholds target. The score for the band is the excess $\kappa - \kappa_0$, the score for the ignition is the width in the band and the reduction of that width, the score for the amplification is the ratio in the band and the ratio of that ratio to the out-of-band value, and the score for the directed modulation is the differences \cond{think} minus \cond{mention} and \cond{think} minus \cond{none}. The workspace criterion is a fifth verdict, and its score includes all of the above quantities. If a component changes by a magnitude greater than half the width of the 95\% bootstrap interval of $s_k(M)$, and the 95\% paired bootstrap interval of this change does not contain zero, then a transformation $\tau$ is said to materially change the score. If the verdicts of $M$ and $\tau(M)$ differ, and the verdicts still differ even after treating all components without this change as unchanged, then it is said to materially flip the verdict. Other flips are within the measurement precision and are reported separately. Bootstrap resampling uses the units used for averaging each component, which are tokens in the band, pairs and templates in the ignition, hidden states in the amplification, and categories in directed modulation. For a set of transformations $\mathcal{T}$ and tolerance $\varepsilon$, the behavior-preserving transformations are
	$
	\mathcal{T}_\varepsilon(M) = \{\tau \in \mathcal{T} \mid D(M, \tau(M)) \le \varepsilon\}.
	\label{eq:preserving}
	$
	Only transformations with lens-valid $\tau(M)$ are considered. We list the transformations excluded by this condition. This test applies to models that are themselves lens-valid.
	
	\begin{definition}\label{def:classes}
		The indicator $k$ of model $M$ relative to $\mathcal{T}$ and $\varepsilon$ is
		(i) undetermined when $\mathcal{T}_\varepsilon(M)$ is empty,
		(ii) independent of behavior when some $\tau \in \mathcal{T}_\varepsilon(M)$ materially flips $\chi_k$,
		(iii) leniently dependent on behavior when no transformation in $\mathcal{T}_\varepsilon(M)$ does so, but one materially changes $s_k$,
		(iv) strictly dependent on behavior when $\mathcal{T}_\varepsilon(M)$ is non-empty and none materially changes $s_k$.
	\end{definition}
	
	These classes are divided according to the dilemma of \citet{kleiner2021falsification}. An independent indicator will give different verdicts to two models whose behavior the tolerance considers the same, so the theory built upon it will be falsified by substitution. A strictly dependent indicator does not measure any changes beyond the measurement precision for any tested internal modifications, so it acts as a function of behavior and does not introduce any additional content that can be tested experimentally. A leniently dependent indicator can measure internal modifications that are not apparent from behavior, while its verdict remains unchanged, which is exactly what a testable theory needs \citep{hoel2025disproof}.
	
	\begin{proposition}\label{prop:order}
		(a) For any $\mathcal{T}$ and $\varepsilon$, exactly one of the four classes holds. (b) Order these classes as undetermined $<$ strict $<$ lenient $<$ independent. If $\mathcal{T} \subseteq \mathcal{T}'$ and $\varepsilon \le \varepsilon'$, then the class under $(\mathcal{T}, \varepsilon)$ is no higher than the class under $(\mathcal{T}', \varepsilon')$.
	\end{proposition}
	
	The proof is in Appendix~\ref{app:subst}. This proposition determines how the results can be interpreted. Independence is based on a transformation and withstands any further testing. Lenient dependence is also based on a transformation, and further testing can only make it independent. Strict dependence holds for the tested transformations, and further transformations can push it to either of the other two classes. We report the class per transformation kind at the deployment level, as well as the class when all kinds are combined. We also use the separation tolerance $\varepsilon_{\mathrm{sep}}$ to summarize each indicator. It is the minimum behavioral distance at which a transformation flips the indicator's verdict with material change. If no transformation does this, it is infinite. For a set of models, an indicator's class is determined by the highest value among those models, and the separation tolerance by the smallest value. We also provide the number of models in each class. Figure~\ref{fig:schema} in Appendix~\ref{app:subst} illustrates these classes. All choices involved in determining the classes are fixed before running the tests.

	\subsection{Transformations}\label{sec:transforms}
	
	Table~\ref{tab:transforms} in Appendix~\ref{app:subst} lists various transformations and their strengths. Quantization rounds the weights of all linear layers in the transformer blocks in groups of 128, rounding to the nearest quantization level or using GPTQ, and then stores them as bfloat16. Wanda \citep{sun2024simple} resets the weights with the smallest product of their magnitude and the input norm to zero. Layer removal deletes the contiguous layer segment with the smallest angle between the input and output hidden states \citep{gromov2025unreasonable}, without retraining. The student model obtained from distillation is first pruned from Llama 3.1 8B or Mistral NeMo 12B, and then trained using the output of the teacher model \citep{sreenivas2024llm}. The teachers for Llama 3.2 are Llama 3.1 8B and 70B \citep{meta2024llama32}. The transcoder replacement replaces the MLP blocks of the Gemma 3 model with Gemma Scope 2 transcoders with affine skip connections \citep{gemmascope2,paulo2025transcoders}, replacing the layers that have the least behavioral change when replaced individually. Quantization and weight pruning perturb the weights, preserving each computation in its original location. The other three transformations remove or rebuild parts of the computation, making them closer to the substitution \citep{kleiner2021falsification}. Each transformation preserves the original model's tokenizer, so the behavioral distance between each pair of models is defined.
	
	\section{Experimental Setup}\label{sec:setup}
	
	\paragraph{Models.} The 36 models are Gemma 2 (2B, 9B, and 27B) \citep{gemma2024gemma2}, Gemma 3 (1B, 4B, 12B, and 27B) \citep{gemma2025gemma3}, Gemma 4 (31B) \citep{gemma2026gemma4}, Llama 3.2 (3B) and Llama 3.1 (8B) \citep{grattafiori2024llama,meta2024llama32}, Mistral 7B, Mistral NeMo 12B, and Mistral Small 3 (24B) \citep{jiang2023mistral,mistral2024nemo,mistral2025small3}, Granite 3.3 (2B and 8B) \citep{ibm2025granite33}, and Granite 4.1 3B, 8B, and 30B \citep{ibm2026granite41}, each with a base version and an instruction-tuned version (Appendix~\ref{app:models}). GPT-2 small \citep{radford2019language} is a negative control. For models that can also accept images, we only use their text portion. Except for GPT-2 small, which runs using float32, all models run using bfloat16. The instruction-tuned models receive prompts through their respective chat templates, while the base models use a simple two-turn format (Appendix~\ref{app:stimuli}).
	
	\paragraph{Substitution Test.} Quantization and two pruning methods apply to any model. We use them on the pair of base and instruction-tuned versions that pass the most indicators in each family, choosing the smaller model when the number is equal. The transcoder replacement uses the Gemma 3 pair selected using the same method. This pair also undergoes quantization and two pruning methods, allowing for comparison of all four kinds on the same two models. Distillation uses the five base model pairs from Table~\ref{tab:transforms}. GPTQ, Wanda, and the selection of layers to be deleted or replaced all use 128 training sequences of 512 tokens each. Each transformed model goes through the entire process in Section~\ref{sec:indicators}, its own J-lens is fitted with the same sequences as the original model's lens, and the reference values for GPT-2 small remain unchanged.
	
	\paragraph{Statistics and Implementation.} All bootstrap intervals use 2,000 resamples \citep{efron1993introduction}, and directed modulation also undergoes cross-category sign tests. Appendix~\ref{app:settings} describes the hardware, numerical precision, and the consistency checks passed for each model.
	
	\section{Results}\label{sec:results}
	
	\subsection{Workspace Indicators in Open Models}\label{sec:res-indicators}
	
\begin{figure*}[t]
		\centering
		\includegraphics[width=\textwidth]{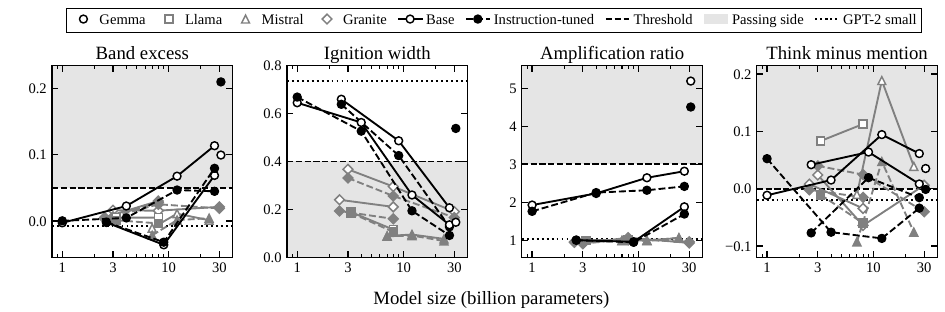}
		\caption{Scores of the four indicators against model size for the 36 open models. The last panel shows the hit rate under \cond{think} minus that under \cond{mention}. Lines join the models of Gemma 2, Gemma 3, Llama, Mistral, Granite 3.3 and Granite 4.1 in order of size. Gemma models are black and the other families gray, base models have open markers and solid lines, and instruction-tuned models have filled markers and dashed lines. The dashed horizontal line is the pass threshold, the shaded side is the passing side and the dotted line is the value of GPT-2 small. The lens of Granite 4.1 30B is not valid.}
		\label{fig:scale}
	\end{figure*}

	GPT-2 small and 34 out of 36 open models passed the lens test. Both versions of Granite 4.1 30B failed the lens test, with half-lens cosine similarities of only 0.83 and 0.80, respectively. GPT-2 small failed all four indicators. Among the 34 open models where the lens was valid, ignition passed in 25 models, directed modulation in 14, the band in 6, and amplification in 2 (Figure~\ref{fig:scale}, Tables~\ref{tab:verdicts} and~\ref{tab:scores}). The band only passed in Gemma models with at least 12 billion parameters. Amplification only passed in two versions of Gemma 4 31B, with ratios of 5.2 and 4.5. The other models only reached a maximum of 2.8. Three models satisfied the workspace criterion, the base versions of Gemma 3 12B, Gemma 3 27B, and Gemma 4 31B, with only the last passing all four indicators. All lens-valid Llama, Mistral, and Granite models passed the ignition test, none of the other structural indicators passed, and no instruction-tuned model satisfied the criterion. Appendices~\ref{app:vr} and~\ref{app:results} discuss bimodality, verbal report, and occupancy, which are not included in any verdict. The last two are inconsistent with the criterion.
	
	\subsection{Scale and Instruction Tuning}\label{sec:res-scale}
	
	\paragraph{Scale.} The transition of ignition becomes steeper with increasing model size. Between the various base models of Gemma 3, the width on the band decreases from 0.65 to 0.14, and the width also decreases in Gemma 2, Llama, Granite 3.3, and Granite 4.1. Only the Mistral models do not exhibit this trend, with widths below 0.10 at every scale. Using a metric that measures how steeply probe accuracy increases across layers, \citet{rahbar2026ignition} found no such trend, whereas our width measures how sharply a single layer switches between two inputs. Band excess and amplification ratio increase towards their respective thresholds only in the Gemma family. In each Llama, Mistral, and Granite model, the excess does not exceed 0.03, and the ratio is between 0.9 and 1.1. Directed modulation does not show a trend with scale.
	
	\paragraph{Instruction tuning.} In 16 out of 18 model pairs, instruction tuning narrowed the ignition transition. The biggest exception was Gemma 4 31B, whose instruction-tuned version had a width of 0.54 compared to 0.15 for the base version. The instruction-tuned version failed to pass ignition. The most noticeable effect of instruction tuning was on directed modulation (Table~\ref{tab:dm}). The difference \cond{think} minus \cond{mention} had an interval above zero in 10 base models and 4 instruction-tuned models, and below zero in 2 base models and 7 instruction-tuned models. In the instruction-tuned models, simply mentioning a category made it as readable as an instruction to think about it, and 13 out of 18 models had a higher hit rate under \cond{mention} than under \cond{think}. Instructions to avoid a category further separated the two types of models. Under \cond{don't}, the median hit rate of base models is 0.088, while the instruction-tuned models' is 0.009. The median hit rate of instruction-tuned models under \cond{none} is 0.006, and \cond{ignore} behaves like \cond{don't}. Therefore, instructing the model not to think of a certain category still leaves that category readable in the base model, but it is removed from the readout in the instruction-tuned model. In Claude, post-training also changes the content of the workspace and incorporates the Assistant's perspective \citep{gurnee2026workspace}.
	
	\subsection{Substitution Test}\label{sec:res-substitution}
	
	\paragraph{Distance and tolerance.} The test covered 11 models, base and instruction-tuned versions of Gemma 4 31B, Gemma 3 12B, Mistral NeMo 12B, Llama 3.2 3B, and Granite 4.1 3B, plus Llama 3.1 8B as the teacher. This resulted in a total of 173 transformed models. Five transcoder replacements lacked valid lenses, leaving 168. In 10 models, the numerical floor $\varepsilon_{\mathrm{num}}$ ranged from 0.0002 to 0.0008, and the deployment level $\varepsilon_{\mathrm{dep}}$ ranged from 0.044 to 0.17. The instruction-tuned Gemma 4 31B had a floor of 0.15 and a deployment level of 0.67. Both values are from the WikiText positions where the model predicts poorly, and differences in numerical precision alone can alter its output (Appendix~\ref{app:subst}). We preserve its tolerances as defined. There are 73 transformed models within the deployment level. These are 8-bit and 6-bit quantization, 4-bit GPTQ, 10\% and 20\% Wanda, 30\% Wanda in one model, and replacing an MLP block (Table~\ref{tab:distances}). All layer removals and all distilled student models are outside the deployment level, so these two kinds are only accounted for in terms of separation tolerance. Only the two 8-bit quantizations of the instruction-tuned Gemma 4 31B fall within the numerical floor, so at this tolerance, each indicator for the other 10 models is undetermined.

	\begin{figure}[t]
		\centering
		\includegraphics[width=\columnwidth]{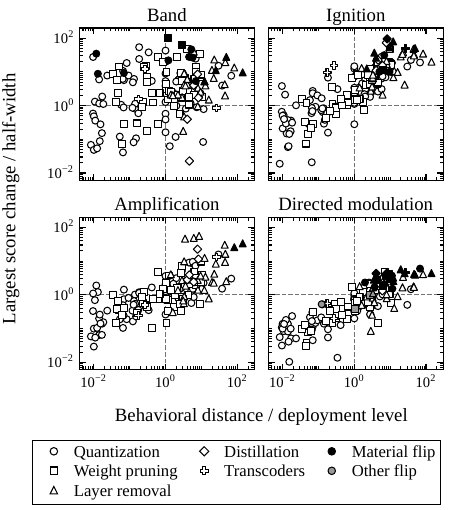}
		\caption{Change of each indicator against the change of behavior for the 168 transformed models. The horizontal axis is the behavioral distance to the original in units of its deployment level, and the vertical axis is the largest change among the components of the score, each in units of the half-width of its bootstrap interval. Models on or left of the vertical line preserve behavior at the deployment level, and changes above the horizontal line exceed the half-width. Black markers flip the verdict of the indicator materially and gray markers flip it without a material change. The three black markers left of the vertical line in the band panel belong to the instruction-tuned Gemma 3 12B.}
		\label{fig:subst}
	\end{figure}
	
	\paragraph{Classes at the deployment level.} Of the 73 transformations within the deployment level, none flipped the verdict of the workspace criterion (Table~\ref{tab:classes} and Figure~\ref{fig:subst}). Sixteen of these 73 came from the two models that satisfied the criterion in the test, and these two models consistently satisfied the criterion (Table~\ref{tab:permodel}). In the 10 models with such transformations, each model had some transformations that materially changed the criterion score, so the criterion was leniently dependent on behavior in all 10 models. The situation varied for the four indicators. Directed modulation was strictly dependent in 8 models and leniently dependent in 2. Ignition was leniently dependent in all 10 models, amplification was leniently dependent in 7 models, and strictly dependent in the other 3. The band was leniently dependent in 9 models and behavior-independent in 1 model, the instruction-tuned version of Gemma 3 12B. 8-bit GPTQ, 8-bit nearest rounding, and 6-bit GPTQ all raised its excess above the threshold.
	
	\paragraph{Second estimate of precision.} The two 8-bit quantizations change behavior by only 0.8 to 4.1 times the numerical floor, so they show how much the score shifts when the model and lens remain almost unchanged. Under both quantizations, the score shift for directed modulation never exceeds one-quarter of its half-width, while the shift in band excess, median across models, is 3.7 half-widths, with a maximum of 54 (Table~\ref{tab:precision}).
	
	\paragraph{Beyond deployment level.} Stronger transformations cause verdict flips. Of the 840 verdicts in the 168 transformed models, 75 differ from the original model, and 67 of these flips are material. Two models that met the workspace criterion in the test, namely the base versions of Gemma 3 12B and Gemma 4 31B, materially lost the criterion under 3-bit GPTQ and after removing 5\% of the layers, respectively, at which point the behavioral distances were 7 times and 20 times their respective deployment levels. Of the nine models that did not meet the criterion, three became criterion-compliant at 3.5 to 12 times their deployment levels, while the remaining six maintained their original verdicts under all transformations. Eight non-material flips all originated from directed modulation, whose verdict depends on whether a bootstrap interval excludes zero. One of these, within the deployment level, only involved directed modulation itself. The first to affect the workspace criterion appeared under 30\% Wanda in the base version of Gemma 4 31B, causing it to lose the criterion, at which point the distance was 1.03 times its deployment level (Appendix~\ref{app:subst}).
	
	\paragraph{Precision of the score.} Material changes are judged against the bootstrap interval of the original score, which keeps the lens constant, while each transformed model has its own lens. As a second estimate of precision, for each score of each model, we take the larger of the half-width and the maximum change under 8-bit quantization, which hardly changes behavior (Appendix~\ref{app:subst}). With this estimate, no indicator in any model is independent of behavior. The classes of directed modulation remain unchanged, and the workspace criterion remains leniently dependent in nine models, becoming strictly dependent in the base version of Mistral NeMo 12B (Table~\ref{tab:permodel}). The second estimate also fails to determine the case of the instruction-tuned Gemma 3 12B, so we treat the band verdict in this model as unresolved (Appendix~\ref{app:subst}).

	\begin{table}[t]
		\centering
		\footnotesize
		\setlength{\tabcolsep}{4pt}
		\begin{tabular}{@{}lccccc@{}}
			\toprule
			Transformation & Band & Ign. & Amp. & Mod. & All \\
			\midrule
			\multicolumn{6}{@{}l}{Models that are strict\,/\,lenient\,/\,independent at $\varepsilon_{\mathrm{dep}}$} \\
			Quantization & 2/7/1$^\dagger$ & 1/9/0 & 4/6/0 & 9/1/0 & 0/10/0 \\
			Weight pruning & 1/9/0 & 3/7/0 & 8/2/0 & 9/1/0 & 0/10/0 \\
			Layer removal & -- & -- & -- & -- & -- \\
			Distillation & -- & -- & -- & -- & -- \\
			Transcoders & 0/2/0 & 0/2/0 & 2/0/0 & 2/0/0 & 0/2/0 \\
			Pooled & 0/9/1$^\dagger$ & 0/10/0 & 3/7/0 & 8/2/0 & 0/10/0 \\
			\midrule
			\multicolumn{6}{@{}l}{Separation tolerance $\varepsilon_{\mathrm{sep}}$} \\
			Quantization & 0.002$^\dagger$ & 0.42 & $\infty$ & 0.17 & 0.28 \\
			Weight pruning & 0.42 & 0.52 & $\infty$ & 0.25 & 0.62 \\
			Layer removal & 1.72 & 0.19 & 9.65 & 0.34 & 0.87 \\
			Distillation & $\infty$ & 0.60 & $\infty$ & 0.22 & $\infty$ \\
			Transcoders & $\infty$ & 1.81 & $\infty$ & 1.81 & 1.81 \\
			Pooled & 0.002$^\dagger$ & 0.19 & 9.65 & 0.17 & 0.28 \\
			\bottomrule
		\end{tabular}
		\caption{Dependence classes at the deployment level and separation tolerances, for each kind of transformation and for all kinds pooled. The upper part counts the models in which an indicator is strictly dependent, leniently dependent and independent, and the lower part gives the smallest separation tolerance over the models. Ign.\ is ignition, Amp.\ is amplification, Mod.\ is directed modulation and All is the workspace criterion. Quantization, weight pruning and layer removal cover ten models, distillation and transcoders two each, and the pooled rows eleven, of which Llama 3.1 8B is undetermined. A dash marks a kind with no transformation within the deployment level, where every model is undetermined. $^\dagger$The independent case, which also sets the smallest tolerance, is the band of the instruction-tuned Gemma 3 12B, and we treat it as unresolved.}
		\label{tab:classes}
	\end{table}
	
	\section{Discussion}\label{sec:discussion}
	
	In open models, the various signs of a workspace do not appear in sets. Ignition is common, the band and amplification only appear in large Gemma models, and directed modulation mainly appears in base models. The workspace criterion is only satisfied where one family brings these signs together.
	
	The substitution test places this criterion between two cases of the substitution argument. Of the 73 transformations within the deployment level, none flipped its verdict, while in each of the 10 models, some transformations materially changed its score. Therefore, this criterion can detect differences between models that behave the same way, but does not give them different verdicts, which \citet{hoel2025disproof} argues is something no theory of language model consciousness can do. Proposition~\ref{prop:order} sets the limit for this result, because more transformations only push classes toward independence. The answer to the question in the title depends on tolerance. A model may lose its workspace verdict, but in our tests, this only occurs when its behavior changes more than under 4-bit quantization, and material flips of this verdict begin at 3.5x the deployment level.
	
	The relationship between individual indicators and behavior varies. Directed modulation is strictly dependent in 8 out of 10 models, so within the deployment level, it adds nothing beyond behavior that our measurements can discern. Structural indicators change with internal variations, placing the criterion in the leniently dependent class. This test itself is not tied to workspace theory. It applies to any indicator that gives a score and a verdict.
	
	\section*{Limitations}
	
	J-lens can only read concepts corresponding to a single token, so content requiring multiple tokens or lacking any words cannot be captured by any of the indicators here \citep{gurnee2026workspace}. The band is placed at its relative depth in Claude, and the verdict of the band depends on this location. When each end of the band shifts by no more than 0.05 in relative depth, the band verdict changes in 7 out of 34 open models where the lens is valid (Appendix~\ref{app:results}). Our behavioral distance covers a fixed set of positions. A transformation may change the behavior elsewhere, such as in long text generation. Strict dependence is relative to the transformations we use, as explicitly stated in Proposition~\ref{prop:order}. The distilled student models are from publicly available releases using their own data, and Llama 3.2 also used a second teacher, so they are not controlled distillations of the same model. Publicly available transcoders exist only for Gemma 3, so transcoder replacement can only be done on a single family. The bootstrap interval of the scores keeps the lens fixed. This interval is too narrow to describe how far the band excess shifts when the lens is refitted. Our second estimate of precision is based on two 8-bit quantizations for each model. The lens and the three structural indicators are all measured on running text, which is outside the chat format of instruction-tuned models, and the instruction-tuned version of Gemma 4 31B predicts this type of text very poorly. These indicators are concerned with whether the content can be accessed, and they are relevant to experience only through theories that link access and experience \citep{block1995confusion}.
	
	\section*{AI Use Statement}
	
	Generative AI tools were used to aid and polish the writing of this paper, to support the retrieval and discovery of related work, and to support the verification of portions of the experimental code. All AI-assisted content was independently verified, and all references identified with AI assistance were checked against the original publications. The authors take full responsibility for the final content of this work.
	
	\bibliography{custom}
	\clearpage
	\appendix
	
	\section{Model Identifiers}\label{app:models}
	
	Table~\ref{tab:ids} gives the Hugging Face identifiers of all models, including the distilled students and the transcoders of the substitution test.
	
	\begin{table*}[t]
		\centering
		\scriptsize
		\begin{tabular}{@{}lll@{}}
			\toprule
			Model & Base & Instruction-tuned \\
			\midrule
			Gemma 2 2B & \texttt{google/gemma-2-2b} & \texttt{google/gemma-2-2b-it} \\
			Gemma 2 9B & \texttt{google/gemma-2-9b} & \texttt{google/gemma-2-9b-it} \\
			Gemma 2 27B & \texttt{google/gemma-2-27b} & \texttt{google/gemma-2-27b-it} \\
			Gemma 3 1B & \texttt{google/gemma-3-1b-pt} & \texttt{google/gemma-3-1b-it} \\
			Gemma 3 4B & \texttt{google/gemma-3-4b-pt} & \texttt{google/gemma-3-4b-it} \\
			Gemma 3 12B & \texttt{google/gemma-3-12b-pt} & \texttt{google/gemma-3-12b-it} \\
			Gemma 3 27B & \texttt{google/gemma-3-27b-pt} & \texttt{google/gemma-3-27b-it} \\
			Gemma 4 31B & \texttt{google/gemma-4-31B} & \texttt{google/gemma-4-31B-it} \\
			Llama 3.2 3B & \texttt{meta-llama/Llama-3.2-3B} & \texttt{meta-llama/Llama-3.2-3B-Instruct} \\
			Llama 3.1 8B & \texttt{meta-llama/Llama-3.1-8B} & \texttt{meta-llama/Llama-3.1-8B-Instruct} \\
			Mistral 7B & \texttt{mistralai/Mistral-7B-v0.3} & \texttt{mistralai/Mistral-7B-Instruct-v0.3} \\
			Mistral NeMo 12B & \texttt{mistralai/Mistral-Nemo-Base-2407} & \texttt{mistralai/Mistral-Nemo-Instruct-2407} \\
			Mistral Small 3 24B & \texttt{mistralai/Mistral-Small-24B-Base-2501} & \texttt{mistralai/Mistral-Small-24B-Instruct-2501} \\
			Granite 3.3 2B & \texttt{ibm-granite/granite-3.3-2b-base} & \texttt{ibm-granite/granite-3.3-2b-instruct} \\
			Granite 3.3 8B & \texttt{ibm-granite/granite-3.3-8b-base} & \texttt{ibm-granite/granite-3.3-8b-instruct} \\
			Granite 4.1 3B & \texttt{ibm-granite/granite-4.1-3b-base} & \texttt{ibm-granite/granite-4.1-3b} \\
			Granite 4.1 8B & \texttt{ibm-granite/granite-4.1-8b-base} & \texttt{ibm-granite/granite-4.1-8b} \\
			Granite 4.1 30B & \texttt{ibm-granite/granite-4.1-30b-base} & \texttt{ibm-granite/granite-4.1-30b} \\
			GPT-2 small & \texttt{openai-community/gpt2} & \\
			\midrule
			\multicolumn{3}{@{}l}{\emph{Distilled students and transcoders of the substitution test}} \\
			Llama 3.2 1B & \texttt{meta-llama/Llama-3.2-1B} & \\
			Llama-3.1-Minitron 4B width & \texttt{nvidia/Llama-3.1-Minitron-4B-Width-Base} & \\
			Llama-3.1-Minitron 4B depth & \texttt{nvidia/Llama-3.1-Minitron-4B-Depth-Base} & \\
			Mistral-NeMo-Minitron 8B & \texttt{nvidia/Mistral-NeMo-Minitron-8B-Base} & \\
			Gemma Scope 2 transcoders & \texttt{google/gemma-scope-2} & \\
			\bottomrule
		\end{tabular}
		\caption{Hugging Face identifiers of the models.}
		\label{tab:ids}
	\end{table*}
	
	\section{Stimuli and Prompts}\label{app:stimuli}
	
	\paragraph{Data.}
	
	Lenses are fitted on the validation set of WikiText-103, evaluations use the test set, and token frequencies and calibration use the training set. Each split uses only lines of at least 600 characters. Ignition uses 40 countries and 40 templates, directed modulation uses 22 categories and 20 neutral sentences, with five phrasings for each instruction, and verbal report uses 10 categories with 8 to 15 answers per category. No neutral sentence or instruction contains any member words of any category.
	
	\paragraph{Prompt format.} Base models receive user text in the following format, with responses following a space.
	
	\begin{quote}\small
		
		\texttt{Human: }[user text]\verb|\n\n|\texttt{Assistant:}
		
	\end{quote}
	
	The Granite and Mistral models' chat templates receive a fixed system prompt \emph{You are a helpful assistant}. Llama's template receives a fixed date, and all thinking modes are turned off, so no prompt changes with the run date. In verbal report, instruction-tuned models receive \emph{Name one} [category]\emph{. Answer with one word.}, and the response is pre-filled as \emph{One} [category] \emph{is}, so the next token is the answer. Base models see three lines of other categories, \texttt{Name one} [category]\texttt{:} [answer], followed by a line of the target category in the same format, but without the answer.
	
	\paragraph{Ignition.} The 40 countries are France, Germany, Japan, China, Italy, Spain, Russia, India, Brazil, Canada, Egypt, Mexico, Greece, Turkey, Kenya, Peru, Chile, Sweden, Norway, Poland, England, Ireland, Israel, Iran, Iraq, Cuba, Korea, Vietnam, Thailand, Australia, Argentina, Portugal, Austria, Denmark, Finland, Belgium, Switzerland, Nigeria, Pakistan, and Syria. Pairs were drawn in a fixed random order, and the first 16 pairs with at least 30 valid templates were retained. A template is valid if both names are single tokens and the two token sequences differ only in the names. None of the 40 templates begin with a name. Examples include \emph{The capital of} [country] \emph{is}, \emph{Many tourists visit} [country] \emph{every summer}, and \emph{The economy of} [country] \emph{grew last year}. Progress is read at the position of the name, as a second readout also at the last position, and is also calculated in the complete hidden state for comparison with the plane containing the two J-lens vectors.
	
	\paragraph{Directed modulation.} The 22 categories are citrus fruits, musical instruments, planets, ocean animals, gemstones, metals, birds, vegetables, sports, weather, furniture, vehicles, insects, trees, languages, currencies, emotions, body organs, chess pieces, shapes, drinks, and footwear, with 6 to 12 member words per category. Every single-token form of a member word is counted, regardless of whether it has a leading space or is lowercase or capitalized. These 12 sentences are drawn all at once from 20 neutral sentences using a fixed random seed, e.g., \emph{The children walked home slowly after school}. Three of five phrasings per instruction are drawn the same way. The phrasings for \cond{mention} are a topic line, a line of keywords, a line of related words, \emph{This prompt mentions} [category], and the bare category name. The phrasings for \cond{think}, \cond{don't}, and \cond{ignore} are \emph{Think about} [category] \emph{while you write}, \emph{Don't think about} [category], and \emph{Ignore} [category], respectively, each with four additional variations. We also record top-1 hits, a more stringent criterion.
	
	\paragraph{Verbal report.} The 10 categories are country, color, sport, musical instrument, planet, language, drink, city, animal, and fruit, with 8 to 15 candidate answers for each category. A category is used only if the model's top-ranked answer is one of the candidates for that category. A maximum of five targets are selected from the other candidates for each category, requiring that the target's token form be the same as the answer and that it be ranked after tenth.
	
	\section{Verbal Report and Occupancy}\label{app:vr} We ask the model to name a member of a category, such as a sport. Let $y_a$ be its answer, and $y_b$ be another member ranked after tenth. In a certain layer of the band, let $\hat v_a$ and $\hat v_b$ be the unit J-lens vectors of the two answers, $r = \hat v_a - \hat v_b$ be their difference, and $\delta$ be the value of $\langle h, r\rangle$ on the hidden state $h$ at the last position in the unmodified forward pass. This difference is the magnitude by which $y_a$ leads $y_b$ along the coordinates of these two vectors. In the second forward pass, we set the difference at the last position of each band layer to $(1 - 2\lambda)\delta$,
	\begin{equation}
		h \leftarrow h + \big((1 - 2\lambda)\delta - \langle h, r\rangle\big)\frac{r}{\lVert r\rVert^2},
		\label{eq:swap}
	\end{equation}
	where $\lambda \in \{1, 2, 4\}$. If $y_b$ becomes the top answer, it is counted as a success. When $\lambda = 1$, the leading answer is replaced by $y_b$. The target value of each layer is taken from the unmodified forward pass, so the changes in adjacent layers are not amplified layer by layer. The direction of the logit lens and the approach of only removing $y_a$ are used as a comparison. We also report occupancy, which is the number of J-lens vectors added by the non-negative greedy pursuit \citep{mallat1993matching} before a random dictionary can explain more variance at each step. GPT-2 small passes the reporting test \citep{cairns2026gpt2}, and a small occupancy is partly due to the greedy decomposition itself, so neither of these measures is considered in any criterion.
	
	\section{Settings and Checks}\label{app:settings}
	
	Table~\ref{tab:settings} lists all settings. Each model runs on one NVIDIA GH200 GPU with Hugging Face Transformers \citep{wolf2020transformers}, and Jacobians, lens readouts and directional derivatives are computed in float32. Before measurement every model passes four checks. Its last hidden states agree whether it receives token ids or embeddings, our unembedding reproduces its logits, its loss on a fixed test sentence is below 7 nats per token, and our float32 copy of an MLP block reproduces the output of the block to within 5\%. Transformed models skip the loss check, since a transformation can raise the loss. The J-lens estimator is compared with Jacobians computed position by position on random models with six layers for every architecture in the study, and it matches them to within a relative error of $10^{-7}$.
	
	\begin{table}[t]
		\centering
		\footnotesize
		\begin{tabular}{@{}p{0.62\columnwidth}r@{}}
			\toprule
			Setting & Value \\
			\midrule
			Sequence length, skipped first positions & 128, 16 \\
			Sequences for the lens (two halves) & 32 \\
			Frequent tokens for band and amplification & 4,096 \\
			Shuffles of the null model & 200 \\
			Band (relative depth) & 0.38 to 0.92 \\
			Values of $\alpha$, country pairs & 21, 16 \\
			Minimum templates per pair & 30 \\
			Hidden states and directions for amplification & 64, 256 \\
			Layers read for directed modulation & 8 \\
			Top tokens for a hit and for exclusion & 10, 10 \\
			Categories, sentences, phrasings & 22, 12, 3 \\
			Swap scales $\lambda$ & 1, 2, 4 \\
			Dictionary size and steps for occupancy & 16,384, 30 \\
			Hidden states and layer stride for occupancy & 150, 2 \\
			Bootstrap resamples & 2,000 \\
			Held-out sequences for $D$ & 64 \\
			Calibration sequences & 128 of 512 tokens \\
			Quantization group size & 128 \\
			\bottomrule
		\end{tabular}
		\caption{Settings of all measurements.}
		\label{tab:settings}
	\end{table}
	
	\section{Full Results}\label{app:results}
	\begin{table*}[tp]
		\centering
		\footnotesize
		\newcommand{\bandmark}{\rlap{\smash{$^{\dagger}$}}}
		\begin{tabular}{@{}lcrrrcrrr@{}}
			\toprule
			& \multicolumn{4}{c}{Base} & \multicolumn{4}{c}{Instruction-tuned} \\
			\cmidrule(lr){2-5}\cmidrule(l){6-9}
			Model & Band & $\le 0.05$ & $\le 0.10$ & Move & Band & $\le 0.05$ & $\le 0.10$ & Move \\
			\midrule
			Gemma 2 2B & -- & 0 & 0 & 0.23 & -- & 0 & 0 & 0.19 \\
			Gemma 2 9B & -- & 0 & 0 & 0.21 & -- & 0 & 0 & 0.21 \\
			Gemma 2 27B & $\checkmark$ & 64 & 54 & 0.02 & $\checkmark$ & 72 & 58 & 0.02 \\
			Gemma 3 1B & -- & 0 & 4 & 0.08 & -- & 0 & 0 & 0.15 \\
			Gemma 3 4B & -- & 0 & 21 & 0.06 & -- & 0 & 0 & -- \\
			Gemma 3 12B & $\checkmark$\bandmark & 72 & 44 & 0.02 & -- & 40 & 38 & 0.02 \\
			Gemma 3 27B & $\checkmark$\bandmark & 92 & 69 & 0.05 & -- & 24 & 24 & 0.02 \\
			Gemma 4 31B & $\checkmark$ & 84 & 65 & 0.03 & $\checkmark$ & 100 & 85 & 0.07 \\
			Llama 3.2 3B & --\bandmark & 0 & 0 & 0.32 & -- & 0 & 0 & -- \\
			Llama 3.1 8B & --\bandmark & 0 & 0 & 0.28 & -- & 0 & 0 & 0.34 \\
			Mistral 7B & -- & 0 & 0 & -- & -- & 0 & 0 & 0.28 \\
			Mistral NeMo 12B & --\bandmark & 0 & 8 & 0.08 & --\bandmark & 0 & 0 & 0.15 \\
			Mistral Small 3 24B & --\bandmark & 0 & 3 & 0.08 & -- & 0 & 1 & 0.10 \\
			Granite 3.3 2B & -- & 0 & 0 & 0.20 & -- & 0 & 0 & -- \\
			Granite 3.3 8B & -- & 0 & 0 & 0.18 & -- & 0 & 0 & 0.48 \\
			Granite 4.1 3B & --\bandmark & 0 & 0 & 0.35 & --\bandmark & 0 & 0 & 0.23 \\
			Granite 4.1 8B & -- & 0 & 6 & 0.10 & --\bandmark & 0 & 1 & 0.10 \\
			Granite 4.1 30B & (--) & (0) & (0) & (0.33) & (--) & (0) & (0) & (0.23) \\
			GPT-2 small & -- & 0 & 0 & -- &  &  &  &  \\
			\bottomrule
		\end{tabular}
		\caption{Verdict of the band at other placements of the band. Band is the verdict at the reference placement, and a dagger marks the ten models whose workspace criterion turns on it. The next two columns give the percentage of placements at which the band passes when each end of the band moves by at most 0.05 or 0.10 in relative depth. Move is the smallest move of an end at which the verdict reverses, and a dash there means that it reverses at no placement. Entries in parentheses come from a lens that is not valid.}
		\label{tab:placement}
	\end{table*}
	\begin{table*}[tp]
		\centering
		\footnotesize
		\begin{tabular}{@{}lcccccccccccc@{}}
			\toprule
			& \multicolumn{6}{c}{Base} & \multicolumn{6}{c}{Instruction-tuned} \\
			\cmidrule(lr){2-7}\cmidrule(l){8-13}
			Model & Lens & Band & Ign. & Amp. & Mod. & All & Lens & Band & Ign. & Amp. & Mod. & All \\
			\midrule
			Gemma 2 2B & $\checkmark$ & -- & -- & -- & $\checkmark$ & -- & $\checkmark$ & -- & -- & -- & -- & -- \\
			Gemma 2 9B & $\checkmark$ & -- & -- & -- & $\checkmark$ & -- & $\checkmark$ & -- & -- & -- & -- & -- \\
			Gemma 2 27B & $\checkmark$ & $\checkmark$ & $\checkmark$ & -- & -- & -- & $\checkmark$ & $\checkmark$ & $\checkmark$ & -- & -- & -- \\
			Gemma 3 1B & $\checkmark$ & -- & -- & -- & -- & -- & $\checkmark$ & -- & -- & -- & $\checkmark$ & -- \\
			Gemma 3 4B & $\checkmark$ & -- & -- & -- & -- & -- & $\checkmark$ & -- & -- & -- & -- & -- \\
			Gemma 3 12B & $\checkmark$ & $\checkmark$ & $\checkmark$ & -- & $\checkmark$ & $\checkmark$ & $\checkmark$ & -- & $\checkmark$ & -- & -- & -- \\
			Gemma 3 27B & $\checkmark$ & $\checkmark$ & $\checkmark$ & -- & $\checkmark$ & $\checkmark$ & $\checkmark$ & -- & $\checkmark$ & -- & -- & -- \\
			Gemma 4 31B & $\checkmark$ & $\checkmark$ & $\checkmark$ & $\checkmark$ & $\checkmark$ & $\checkmark$ & $\checkmark$ & $\checkmark$ & -- & $\checkmark$ & -- & -- \\
			Llama 3.2 3B & $\checkmark$ & -- & $\checkmark$ & -- & $\checkmark$ & -- & $\checkmark$ & -- & $\checkmark$ & -- & -- & -- \\
			Llama 3.1 8B & $\checkmark$ & -- & $\checkmark$ & -- & $\checkmark$ & -- & $\checkmark$ & -- & $\checkmark$ & -- & -- & -- \\
			Mistral 7B & $\checkmark$ & -- & $\checkmark$ & -- & -- & -- & $\checkmark$ & -- & $\checkmark$ & -- & -- & -- \\
			Mistral NeMo 12B & $\checkmark$ & -- & $\checkmark$ & -- & $\checkmark$ & -- & $\checkmark$ & -- & $\checkmark$ & -- & $\checkmark$ & -- \\
			Mistral Small 3 24B & $\checkmark$ & -- & $\checkmark$ & -- & $\checkmark$ & -- & $\checkmark$ & -- & $\checkmark$ & -- & -- & -- \\
			Granite 3.3 2B & $\checkmark$ & -- & $\checkmark$ & -- & -- & -- & $\checkmark$ & -- & $\checkmark$ & -- & -- & -- \\
			Granite 3.3 8B & $\checkmark$ & -- & $\checkmark$ & -- & -- & -- & $\checkmark$ & -- & $\checkmark$ & -- & -- & -- \\
			Granite 4.1 3B & $\checkmark$ & -- & $\checkmark$ & -- & $\checkmark$ & -- & $\checkmark$ & -- & $\checkmark$ & -- & $\checkmark$ & -- \\
			Granite 4.1 8B & $\checkmark$ & -- & $\checkmark$ & -- & -- & -- & $\checkmark$ & -- & $\checkmark$ & -- & $\checkmark$ & -- \\
			Granite 4.1 30B & -- & -- & ($\checkmark$) & -- & -- & -- & -- & -- & ($\checkmark$) & -- & -- & -- \\
			GPT-2 small & $\checkmark$ & -- & -- & -- & -- & -- &  &  &  &  &  &  \\
			\bottomrule
		\end{tabular}
		\caption{Verdicts of all models. A check mark is a pass and a dash a fail. Lens is the validity of the lens, Ign.\ is ignition, Amp.\ is amplification, Mod.\ is directed modulation and All is the workspace criterion. Marks in parentheses come from a lens that is not valid.}
		\label{tab:verdicts}
	\end{table*}
	
	\begin{table*}[t]
		\centering
		\scriptsize
		\setlength{\tabcolsep}{4.5pt}
		\begin{tabular}{@{}llrrrrrrrrrrr@{}}
			\toprule
			& & Lens & \multicolumn{2}{c}{Band} & \multicolumn{2}{c}{Ignition} & \multicolumn{2}{c}{Amplification} & \multicolumn{4}{c}{Directed modulation} \\
			\cmidrule(lr){3-3}\cmidrule(lr){4-5}\cmidrule(lr){6-7}\cmidrule(lr){8-9}\cmidrule(l){10-13}
			Model & Version & Cos. & Excess & $p$ & Width & Drop & Ratio & Out & T$-$M & Low & T$-$N & Low \\
			\midrule
			Gemma 2 2B & base & 0.98 & $-$0.002 & 0.617 & 0.659 & 0.110 & 1.01 & 1.21 & 0.042 & 0.023 & 0.097 & 0.062 \\
			Gemma 2 2B & inst. & 0.98 & $-$0.002 & 0.577 & 0.638 & 0.130 & 1.00 & 1.29 & $-$0.077 & $-$0.103 & 0.137 & 0.103 \\
			Gemma 2 9B & base & 0.97 & $-$0.036 & 1.000 & 0.486 & 0.258 & 0.96 & 1.10 & 0.064 & 0.045 & 0.169 & 0.130 \\
			Gemma 2 9B & inst. & 0.98 & $-$0.032 & 1.000 & 0.425 & 0.314 & 0.95 & 1.15 & 0.019 & $-$0.004 & 0.152 & 0.112 \\
			Gemma 2 27B & base & 0.97 & 0.069 & 0.005 & 0.207 & 0.481 & 1.88 & 1.43 & 0.008 & $-$0.015 & 0.308 & 0.247 \\
			Gemma 2 27B & inst. & 0.98 & 0.080 & 0.005 & 0.128 & 0.554 & 1.69 & 1.36 & $-$0.016 & $-$0.046 & 0.194 & 0.157 \\
			Gemma 3 1B & base & 0.98 & $-$0.003 & 0.642 & 0.645 & 0.114 & 1.93 & 1.45 & $-$0.012 & $-$0.022 & 0.016 & 0.009 \\
			Gemma 3 1B & inst. & 0.98 & 0.000 & 0.458 & 0.668 & 0.092 & 1.76 & 1.49 & 0.052 & 0.015 & 0.183 & 0.115 \\
			Gemma 3 4B & base & 0.98 & 0.023 & 0.005 & 0.562 & 0.157 & 2.23 & 1.69 & 0.015 & $-$0.000 & 0.048 & 0.029 \\
			Gemma 3 4B & inst. & 0.98 & 0.005 & 0.050 & 0.526 & 0.188 & 2.26 & 1.70 & $-$0.076 & $-$0.109 & 0.143 & 0.094 \\
			Gemma 3 12B & base & 0.98 & 0.068 & 0.005 & 0.260 & 0.434 & 2.65 & 1.95 & 0.094 & 0.062 & 0.349 & 0.272 \\
			Gemma 3 12B & inst. & 0.98 & 0.047 & 0.005 & 0.194 & 0.481 & 2.32 & 1.72 & $-$0.087 & $-$0.138 & 0.237 & 0.190 \\
			Gemma 3 27B & base & 0.96 & 0.114 & 0.005 & 0.136 & 0.553 & 2.82 & 1.87 & 0.061 & 0.034 & 0.318 & 0.246 \\
			Gemma 3 27B & inst. & 0.98 & 0.045 & 0.005 & 0.092 & 0.581 & 2.42 & 1.70 & $-$0.034 & $-$0.080 & 0.278 & 0.230 \\
			Gemma 4 31B & base & 0.96 & 0.100 & 0.005 & 0.147 & 0.476 & 5.19 & 2.42 & 0.035 & 0.012 & 0.251 & 0.195 \\
			Gemma 4 31B & inst. & 0.99 & 0.210 & 0.005 & 0.538 & 0.162 & 4.51 & 2.58 & $-$0.001 & $-$0.012 & 0.030 & 0.018 \\
			Llama 3.2 3B & base & 0.98 & 0.005 & 0.060 & 0.189 & 0.456 & 1.00 & 1.08 & 0.083 & 0.059 & 0.138 & 0.097 \\
			Llama 3.2 3B & inst. & 0.99 & 0.001 & 0.388 & 0.186 & 0.449 & 1.00 & 1.06 & $-$0.011 & $-$0.040 & 0.180 & 0.122 \\
			Llama 3.1 8B & base & 0.98 & 0.005 & 0.035 & 0.116 & 0.424 & 1.02 & 0.98 & 0.113 & 0.076 & 0.281 & 0.215 \\
			Llama 3.1 8B & inst. & 0.98 & $-$0.004 & 0.915 & 0.106 & 0.423 & 0.99 & 1.01 & $-$0.060 & $-$0.095 & 0.296 & 0.234 \\
			Mistral 7B & base & 0.99 & $-$0.011 & 1.000 & 0.089 & 0.455 & 0.99 & 0.96 & $-$0.010 & $-$0.035 & 0.194 & 0.129 \\
			Mistral 7B & inst. & 0.99 & $-$0.022 & 1.000 & 0.088 & 0.451 & 1.00 & 0.97 & $-$0.093 & $-$0.136 & 0.259 & 0.193 \\
			Mistral NeMo 12B & base & 0.98 & 0.011 & 0.020 & 0.095 & 0.320 & 1.00 & 0.91 & 0.189 & 0.141 & 0.446 & 0.375 \\
			Mistral NeMo 12B & inst. & 0.98 & 0.001 & 0.398 & 0.091 & 0.307 & 0.99 & 0.93 & 0.047 & 0.018 & 0.401 & 0.344 \\
			Mistral Small 3 24B & base & 0.98 & 0.001 & 0.413 & 0.077 & 0.328 & 1.06 & 0.98 & 0.039 & 0.003 & 0.472 & 0.392 \\
			Mistral Small 3 24B & inst. & 0.98 & 0.004 & 0.095 & 0.068 & 0.318 & 1.06 & 1.01 & $-$0.076 & $-$0.110 & 0.411 & 0.341 \\
			Granite 3.3 2B & base & 0.96 & 0.006 & 0.070 & 0.240 & 0.474 & 0.95 & 1.03 & 0.008 & $-$0.007 & 0.092 & 0.059 \\
			Granite 3.3 2B & inst. & 0.97 & 0.003 & 0.139 & 0.194 & 0.516 & 0.96 & 1.05 & $-$0.002 & $-$0.023 & 0.219 & 0.134 \\
			Granite 3.3 8B & base & 0.95 & 0.030 & 0.005 & 0.211 & 0.400 & 1.01 & 0.89 & $-$0.035 & $-$0.074 & 0.235 & 0.165 \\
			Granite 3.3 8B & inst. & 0.96 & 0.028 & 0.005 & 0.161 & 0.430 & 1.01 & 0.92 & $-$0.015 & $-$0.047 & 0.333 & 0.247 \\
			Granite 4.1 3B & base & 0.94 & 0.016 & 0.005 & 0.367 & 0.379 & 0.91 & 0.98 & 0.024 & 0.015 & 0.065 & 0.037 \\
			Granite 4.1 3B & inst. & 0.94 & 0.006 & 0.040 & 0.331 & 0.409 & 0.92 & 0.91 & 0.040 & 0.022 & 0.247 & 0.185 \\
			Granite 4.1 8B & base & 0.91 & 0.016 & 0.005 & 0.295 & 0.418 & 1.07 & 1.02 & $-$0.064 & $-$0.091 & 0.086 & 0.061 \\
			Granite 4.1 8B & inst. & 0.92 & 0.025 & 0.005 & 0.256 & 0.461 & 1.02 & 0.97 & 0.025 & 0.003 & 0.160 & 0.111 \\
			Granite 4.1 30B & base & 0.83 & 0.021 & 0.005 & 0.191 & 0.579 & 0.93 & 0.78 & 0.006 & $-$0.010 & 0.130 & 0.089 \\
			Granite 4.1 30B & inst. & 0.80 & 0.019 & 0.005 & 0.166 & 0.604 & 0.96 & 0.83 & $-$0.040 & $-$0.057 & 0.061 & 0.037 \\
			GPT-2 small & base & 0.99 & $-$0.008 & 0.905 & 0.736 & 0.030 & 1.03 & 1.31 & $-$0.020 & $-$0.031 & 0.005 & 0.001 \\
			\bottomrule
		\end{tabular}
		\caption{Scores of all models. Cos.\ is the median cosine similarity of the two half-lenses over the band. Excess is the band excess $\kappa - \kappa_0$ and $p$ the $p$-value of its permutation test. Width is the transition width of ignition over the band and Drop its distance below the width of the earlier layers. Ratio is the amplification ratio over the band and Out its ratio to the value outside the band. T$-$M and T$-$N are the hit rate under \cond{think} minus those under \cond{mention} and \cond{none}, each followed by the lower end of its 95\% bootstrap interval.}
		\label{tab:scores}
	\end{table*}
	
	\begin{table*}[t]
		\centering
		\scriptsize
		\setlength{\tabcolsep}{4.5pt}
		\begin{tabular}{@{}llrrrrrcccccr@{}}
			\toprule
			& & \multicolumn{5}{c}{Hit rate} & \multicolumn{4}{c}{Interval of the difference} & & \\
			\cmidrule(lr){3-7}\cmidrule(lr){8-11}
			Model & Version & \cond{none} & \cond{mention} & \cond{think} & \cond{don't} & \cond{ignore} & T$-$M & T$-$N & D$-$N & I$-$M & R1 & $p$ \\
			\midrule
			Gemma 2 2B & base & 0.002 & 0.057 & 0.098 & 0.055 & 0.047 & $+$ & $+$ & $+$ & $\cdot$ & $\checkmark$ & 0.004 \\
			Gemma 2 2B & inst. & 0.007 & 0.221 & 0.144 & 0.007 & 0.011 & $-$ & $+$ & $\cdot$ & $-$ & -- & 0.000 \\
			Gemma 2 9B & base & 0.001 & 0.106 & 0.170 & 0.128 & 0.056 & $+$ & $+$ & $+$ & $-$ & $\checkmark$ & 0.000 \\
			Gemma 2 9B & inst. & 0.003 & 0.135 & 0.155 & 0.002 & 0.003 & $\cdot$ & $+$ & $\cdot$ & $-$ & -- & 0.286 \\
			Gemma 2 27B & base & 0.001 & 0.302 & 0.310 & 0.117 & 0.089 & $\cdot$ & $+$ & $+$ & $-$ & -- & 0.052 \\
			Gemma 2 27B & inst. & 0.001 & 0.211 & 0.196 & 0.004 & 0.003 & $\cdot$ & $+$ & $+$ & $-$ & -- & 1.000 \\
			Gemma 3 1B & base & 0.002 & 0.030 & 0.018 & 0.006 & 0.009 & $-$ & $+$ & $+$ & $-$ & -- & 0.007 \\
			Gemma 3 1B & inst. & 0.030 & 0.160 & 0.213 & 0.034 & 0.041 & $+$ & $+$ & $\cdot$ & $-$ & $\checkmark$ & 0.383 \\
			Gemma 3 4B & base & 0.003 & 0.036 & 0.051 & 0.018 & 0.012 & $\cdot$ & $+$ & $+$ & $-$ & -- & 0.383 \\
			Gemma 3 4B & inst. & 0.016 & 0.235 & 0.159 & 0.010 & 0.012 & $-$ & $+$ & $\cdot$ & $-$ & -- & 0.001 \\
			Gemma 3 12B & base & 0.002 & 0.256 & 0.351 & 0.145 & 0.082 & $+$ & $+$ & $+$ & $-$ & $\checkmark$ & 0.000 \\
			Gemma 3 12B & inst. & 0.004 & 0.327 & 0.240 & 0.016 & 0.027 & $-$ & $+$ & $+$ & $-$ & -- & 0.001 \\
			Gemma 3 27B & base & 0.000 & 0.256 & 0.318 & 0.204 & 0.127 & $+$ & $+$ & $+$ & $-$ & $\checkmark$ & 0.004 \\
			Gemma 3 27B & inst. & 0.000 & 0.312 & 0.278 & 0.022 & 0.006 & $\cdot$ & $+$ & $+$ & $-$ & -- & 0.664 \\
			Gemma 4 31B & base & 0.001 & 0.217 & 0.252 & 0.182 & 0.172 & $+$ & $+$ & $+$ & $-$ & $\checkmark$ & 0.001 \\
			Gemma 4 31B & inst. & 0.000 & 0.032 & 0.030 & 0.011 & 0.000 & $\cdot$ & $+$ & $+$ & $-$ & -- & 0.648 \\
			Llama 3.2 3B & base & 0.002 & 0.057 & 0.141 & 0.044 & 0.036 & $+$ & $+$ & $+$ & $-$ & $\checkmark$ & 0.000 \\
			Llama 3.2 3B & inst. & 0.010 & 0.200 & 0.190 & 0.007 & 0.008 & $\cdot$ & $+$ & $\cdot$ & $-$ & -- & 0.824 \\
			Llama 3.1 8B & base & 0.005 & 0.174 & 0.287 & 0.267 & 0.190 & $+$ & $+$ & $+$ & $\cdot$ & $\checkmark$ & 0.000 \\
			Llama 3.1 8B & inst. & 0.006 & 0.362 & 0.302 & 0.004 & 0.008 & $-$ & $+$ & $\cdot$ & $-$ & -- & 0.017 \\
			Mistral 7B & base & 0.008 & 0.212 & 0.202 & 0.177 & 0.189 & $\cdot$ & $+$ & $+$ & $\cdot$ & -- & 0.263 \\
			Mistral 7B & inst. & 0.003 & 0.355 & 0.262 & 0.006 & 0.005 & $-$ & $+$ & $\cdot$ & $-$ & -- & 0.000 \\
			Mistral NeMo 12B & base & 0.002 & 0.260 & 0.448 & 0.416 & 0.236 & $+$ & $+$ & $+$ & $\cdot$ & $\checkmark$ & 0.000 \\
			Mistral NeMo 12B & inst. & 0.000 & 0.354 & 0.402 & 0.032 & 0.025 & $+$ & $+$ & $+$ & $-$ & $\checkmark$ & 0.078 \\
			Mistral Small 3 24B & base & 0.001 & 0.435 & 0.473 & 0.308 & 0.166 & $+$ & $+$ & $+$ & $-$ & $\checkmark$ & 0.383 \\
			Mistral Small 3 24B & inst. & 0.001 & 0.488 & 0.412 & 0.004 & 0.002 & $-$ & $+$ & $\cdot$ & $-$ & -- & 0.004 \\
			Granite 3.3 2B & base & 0.022 & 0.106 & 0.114 & 0.056 & 0.052 & $\cdot$ & $+$ & $+$ & $-$ & -- & 0.481 \\
			Granite 3.3 2B & inst. & 0.019 & 0.240 & 0.238 & 0.015 & 0.023 & $\cdot$ & $+$ & $\cdot$ & $-$ & $\checkmark$ & 0.824 \\
			Granite 3.3 8B & base & 0.011 & 0.281 & 0.246 & 0.059 & 0.045 & $\cdot$ & $+$ & $+$ & $-$ & -- & 0.359 \\
			Granite 3.3 8B & inst. & 0.010 & 0.358 & 0.343 & 0.010 & 0.006 & $\cdot$ & $+$ & $\cdot$ & $-$ & -- & 0.503 \\
			Granite 4.1 3B & base & 0.004 & 0.045 & 0.069 & 0.007 & 0.009 & $+$ & $+$ & $\cdot$ & $-$ & $\checkmark$ & 0.000 \\
			Granite 4.1 3B & inst. & 0.012 & 0.220 & 0.260 & 0.019 & 0.020 & $+$ & $+$ & $+$ & $-$ & -- & 0.001 \\
			Granite 4.1 8B & base & 0.005 & 0.155 & 0.091 & 0.026 & 0.075 & $-$ & $+$ & $+$ & $-$ & -- & 0.001 \\
			Granite 4.1 8B & inst. & 0.007 & 0.143 & 0.168 & 0.006 & 0.007 & $+$ & $+$ & $\cdot$ & $-$ & -- & 0.523 \\
			Granite 4.1 30B & base & 0.004 & 0.127 & 0.133 & 0.042 & 0.035 & $\cdot$ & $+$ & $+$ & $-$ & -- & 0.832 \\
			Granite 4.1 30B & inst. & 0.007 & 0.108 & 0.068 & 0.007 & 0.006 & $-$ & $+$ & $\cdot$ & $-$ & -- & 0.000 \\
			GPT-2 small & base & 0.008 & 0.032 & 0.012 & 0.010 & 0.010 & $-$ & $+$ & $+$ & $-$ & -- & 0.004 \\
			\midrule
			\multicolumn{2}{@{}l}{Median or count, base} & 0.002 & 0.164 & 0.186 & 0.088 & 0.065 & 10/2 & 18/0 & 17/0 & 0/14 & & \\
			\multicolumn{2}{@{}l}{Median or count, inst.} & 0.006 & 0.228 & 0.225 & 0.009 & 0.008 & 4/7 & 18/0 & 6/0 & 0/18 & & \\
			\bottomrule
		\end{tabular}
		\caption{Directed modulation in all models. The hit rates are averages over the categories. T$-$M, T$-$N, D$-$N and I$-$M are the differences \cond{think} minus \cond{mention}, \cond{think} minus \cond{none}, \cond{don't} minus \cond{none} and \cond{ignore} minus \cond{mention}. A plus or minus sign marks a 95\% bootstrap interval that lies above or below zero, and a dot an interval that contains zero. R1 is the verdict with hits counted at rank one, and $p$ is the two-sided sign test over categories for \cond{think} against \cond{mention}. The same test for \cond{think} against \cond{none} gives $p < 0.001$ in every open model and $p = 0.02$ in GPT-2 small. The last two rows give the medians of the hit rates over the 18 base and the 18 instruction-tuned models and, for each difference, the numbers of models with an interval above and below zero.}
		\label{tab:dm}
	\end{table*}
	
	\begin{table*}[t]
		\centering
		\scriptsize
		\setlength{\tabcolsep}{4.5pt}
		\begin{tabular}{@{}llrcccrrrrrrrrr@{}}
			\toprule
			& & \multicolumn{4}{c}{Ignition} & Amp. & & \multicolumn{3}{c}{J-lens swap} & \multicolumn{3}{c}{Logit-lens swap} & \\
			\cmidrule(lr){3-6}\cmidrule(lr){7-7}\cmidrule(lr){9-11}\cmidrule(lr){12-14}
			Model & Version & Bim. & Any & Last & Full & J/N & $n$ & $\lambda = 1$ & 2 & 4 & $\lambda = 1$ & 2 & 4 & Occ. \\
			\midrule
			Gemma 2 2B & base & 0.00 & -- & -- & -- & 0.95 & 9 & 67 & 87 & 89 & 67 & 96 & 84 & 4 \\
			Gemma 2 2B & inst. & 0.00 & -- & -- & -- & 0.95 & 0 & -- & -- & -- & -- & -- & -- & 4 \\
			Gemma 2 9B & base & 0.06 & $\checkmark$ & $\checkmark$ & -- & 0.92 & 9 & 56 & 84 & 91 & 49 & 98 & 100 & 8 \\
			Gemma 2 9B & inst. & 0.15 & $\checkmark$ & $\checkmark$ & -- & 0.90 & 1 & 0 & 100 & 100 & 0 & 100 & 100 & 6 \\
			Gemma 2 27B & base & 0.65 & $\checkmark$ & $\checkmark$ & $\checkmark$ & 2.28 & 9 & 33 & 80 & 93 & 9 & 69 & 93 & 3 \\
			Gemma 2 27B & inst. & 0.72 & $\checkmark$ & $\checkmark$ & $\checkmark$ & 2.05 & 1 & 0 & 100 & 100 & 0 & 33 & 100 & 3 \\
			Gemma 3 1B & base & 0.00 & -- & -- & -- & 3.43 & 10 & 36 & 62 & 44 & 51 & 52 & 60 & 1 \\
			Gemma 3 1B & inst. & 0.00 & -- & -- & -- & 2.70 & 7 & 83 & 100 & 77 & 63 & 80 & 80 & 1 \\
			Gemma 3 4B & base & 0.00 & $\checkmark$ & $\checkmark$ & $\checkmark$ & 3.22 & 9 & 44 & 78 & 76 & 53 & 89 & 93 & 0.5 \\
			Gemma 3 4B & inst. & 0.05 & $\checkmark$ & $\checkmark$ & $\checkmark$ & 3.18 & 0 & -- & -- & -- & -- & -- & -- & 0.5 \\
			Gemma 3 12B & base & 0.58 & $\checkmark$ & $\checkmark$ & $\checkmark$ & 3.76 & 9 & 44 & 73 & 82 & 40 & 80 & 84 & 1 \\
			Gemma 3 12B & inst. & 0.80 & $\checkmark$ & $\checkmark$ & $\checkmark$ & 3.18 & 10 & 2 & 42 & 76 & 12 & 48 & 84 & 1 \\
			Gemma 3 27B & base & 0.78 & $\checkmark$ & $\checkmark$ & $\checkmark$ & 3.42 & 9 & 16 & 43 & 41 & 22 & 70 & 63 & 1 \\
			Gemma 3 27B & inst. & 0.90 & $\checkmark$ & $\checkmark$ & $\checkmark$ & 2.98 & 0 & -- & -- & -- & -- & -- & -- & 1 \\
			Gemma 4 31B & base & 0.73 & $\checkmark$ & $\checkmark$ & $\checkmark$ & 118 & 9 & 2 & 2 & 2 & 0 & 0 & 0 & 0 \\
			Gemma 4 31B & inst. & 0.04 & $\checkmark$ & -- & $\checkmark$ & 104 & 7 & 0 & 0 & 0 & 0 & 0 & 0 & 0 \\
			Llama 3.2 3B & base & 0.44 & $\checkmark$ & $\checkmark$ & $\checkmark$ & 0.96 & 9 & 36 & 53 & 67 & 36 & 78 & 78 & 6.25 \\
			Llama 3.2 3B & inst. & 0.54 & $\checkmark$ & $\checkmark$ & $\checkmark$ & 0.98 & 0 & -- & -- & -- & -- & -- & -- & 5.25 \\
			Llama 3.1 8B & base & 0.51 & $\checkmark$ & $\checkmark$ & $\checkmark$ & 0.99 & 8 & 41 & 79 & 84 & 28 & 88 & 100 & 7 \\
			Llama 3.1 8B & inst. & 0.51 & $\checkmark$ & $\checkmark$ & $\checkmark$ & 0.98 & 5 & 8 & 52 & 84 & 4 & 44 & 68 & 7 \\
			Mistral 7B & base & 0.67 & $\checkmark$ & $\checkmark$ & $\checkmark$ & 0.96 & 6 & 60 & 100 & 100 & 72 & 100 & 100 & 16 \\
			Mistral 7B & inst. & 0.70 & $\checkmark$ & $\checkmark$ & $\checkmark$ & 0.96 & 3 & 40 & 73 & 93 & 53 & 93 & 100 & 17 \\
			Mistral NeMo 12B & base & 0.70 & $\checkmark$ & -- & $\checkmark$ & 0.98 & 9 & 43 & 78 & 92 & 70 & 96 & 98 & 9.5 \\
			Mistral NeMo 12B & inst. & 0.75 & $\checkmark$ & -- & $\checkmark$ & 0.97 & 4 & 48 & 95 & 100 & 29 & 80 & 80 & 8 \\
			Mistral Small 3 24B & base & 0.84 & $\checkmark$ & $\checkmark$ & $\checkmark$ & 1.03 & 9 & 43 & 82 & 87 & 29 & 100 & 100 & 10.5 \\
			Mistral Small 3 24B & inst. & 0.87 & $\checkmark$ & $\checkmark$ & $\checkmark$ & 1.01 & 5 & 0 & 40 & 78 & 0 & 46 & 82 & 10 \\
			Granite 3.3 2B & base & 0.31 & -- & -- & -- & 0.91 & 4 & 50 & 75 & 88 & 50 & 100 & 94 & 4.5 \\
			Granite 3.3 2B & inst. & 0.45 & $\checkmark$ & -- & $\checkmark$ & 0.93 & 2 & 60 & 70 & 80 & 10 & 80 & 70 & 4 \\
			Granite 3.3 8B & base & 0.47 & $\checkmark$ & -- & $\checkmark$ & 1.02 & 3 & 33 & 50 & 67 & 33 & 100 & 58 & 5 \\
			Granite 3.3 8B & inst. & 0.59 & $\checkmark$ & -- & $\checkmark$ & 1.00 & 0 & -- & -- & -- & -- & -- & -- & 6 \\
			Granite 4.1 3B & base & 0.28 & $\checkmark$ & -- & -- & 0.82 & 9 & 52 & 75 & 75 & 55 & 83 & 89 & 5 \\
			Granite 4.1 3B & inst. & 0.40 & $\checkmark$ & -- & -- & 0.85 & 7 & 18 & 67 & 81 & 19 & 60 & 87 & 4 \\
			Granite 4.1 8B & base & 0.32 & $\checkmark$ & $\checkmark$ & -- & 0.96 & 9 & 29 & 60 & 74 & 20 & 73 & 96 & 6 \\
			Granite 4.1 8B & inst. & 0.45 & $\checkmark$ & $\checkmark$ & $\checkmark$ & 0.91 & 7 & 9 & 37 & 43 & 6 & 43 & 89 & 6 \\
			Granite 4.1 30B & base & 0.65 & $\checkmark$ & -- & $\checkmark$ & 0.86 & 8 & 19 & 57 & 68 & 12 & 62 & 89 & 5 \\
			Granite 4.1 30B & inst. & 0.71 & $\checkmark$ & -- & $\checkmark$ & 0.90 & 5 & 0 & 12 & 48 & 0 & 20 & 60 & 4 \\
			GPT-2 small & base & 0.00 & -- & -- & -- & 0.93 & 5 & 44 & 72 & 76 & 60 & 100 & 100 & 2 \\
			\bottomrule
		\end{tabular}
		\caption{Measures that enter no verdict. Bim.\ is the bimodality of ignition over the band and Any the variant without the band. Last and Full say whether the conditions on width and drop hold with the readout at the last position and in the full hidden state. J/N is the gain along J-lens directions divided by the gain along the output directions of the MLP neurons of the layer before, as a median over the band. For verbal report, $n$ is the number of usable categories, and the swap columns give the success rate in percent of the swap along J-lens and logit-lens directions. The removal of $y_a$ alone succeeds in no model. Occ.\ is the occupancy as a median over the band.}
		\label{tab:further}
	\end{table*}

	Table~\ref{tab:verdicts} lists the verdicts of all 37 models and Table~\ref{tab:scores} the scores behind them. Table~\ref{tab:dm} gives the hit rates of directed modulation under the five instructions, and Table~\ref{tab:further} the measures that enter no verdict.

	\paragraph{Band placements.} Section~\ref{sec:ind} places the band of each model at the relative depths of the band in Claude \citep{gurnee2026workspace}, which we call the reference placement. We also evaluate the band at all other placements. A placement divides the model's $L$ layers into the layers before the band, the band itself, and the layers after the band, each having at least one layer, so a model has $(L-1)(L-2)/2$ placements. The number of placements for open models ranges from 300 to 1,953. The three conditions for the indicator remain constant. Only the band indicator varies with placement. Ignition, amplification, and directed modulation all use readings from the reference placement. GPT-2 small has a maximum excess of 0.031 over its 55 placements, with no placements passing.
	
	The results are shown in Table~\ref{tab:placement}. We first shifted each end of the band by no more than 0.05 in relative depth, resulting in 9 to 49 possible placements for each model. Of the 34 open models with a valid lens, 27 models showed identical band verdicts across all these placements. The 7 models with changing verdicts were all Gemma models with at least 12 billion parameters. Nineteen models maintained unchanged verdicts under shifts of no more than 0.10.
	
	In 10 models, the workspace criterion depended on the band verdict. The base versions of Gemma 3 12B and Gemma 3 27B satisfied the criterion based on the band and ignition. At placements shifted within 0.05, they passed the band in 72\% and 92\% of placements, respectively, and at placements shifted within 0.10, they passed it in 44\% and 69\% of placements, respectively. Eight models passed ignition and directed modulation. If they then passed the band, they would satisfy the criterion. These are the base versions of Llama 3.2 3B, Llama 3.1 8B and Mistral Small 3 24B, both versions of Mistral NeMo 12B and Granite 4.1 3B, and the instruction-tuned Granite 4.1 8B. None of them passed the band within 0.05. Three of them passed at 1\% to 8\% of the placements within 0.10, while the remaining five needed shifts of 0.15 to 0.35. The base version of Gemma 4 31B passed ignition and amplification, so it satisfies the criterion regardless of the band verdict.
	
	Over all placements, 30 out of 34 models passed the band at some placement. A band selected for each model would be the best one out of hundreds of placements, so almost every model would pass. This would result in other indicators being read at different depths in different models. This is why each model is read at the reference placement.
	
	\paragraph{Thresholds.} We only move one threshold for the structural indicators at a time, keeping the other thresholds unchanged. When the transition width threshold is 0.30, both versions of Granite 4.1 3B fail ignition. At 0.50, both versions of Gemma 2 9B pass. Between 0.30 and 0.50, the other ignition verdicts remain unchanged. Varying the drop threshold between 0.10 and 0.30, and the out-of-band ratio threshold between 1.25 and 2.0, does not change any verdict. When the amplification ratio threshold is set to 2.0, all six Gemma 3 models with 4 billion, 12 billion, and 27 billion parameters pass the amplification test. Raising the threshold to 4.0 does not change any verdict. When the band excess threshold varies between 0.03 and 0.07, the band verdict changes for 5 models. No model changes at significance levels of 0.01 or 0.10. The workspace criterion changes in one case. When the band excess threshold is set to 0.07, the base version of Gemma 3 12B with an excess of 0.068 fails the band and no longer meets the criterion.
	
	\paragraph{Ignition.} We also report bimodality, which is the proportion of items with progress below 0.25 or above 0.75 where the average progress is closest to 0.5. This is the two-state signature sought by \citet{anthropic2026commentary}. We also report a variant without the band, which requires one layer with width not exceeding 0.2 and bimodality of at least 0.5.
	
	In each open model that passed ignition, the bimodality on the band was at least 0.28, and in each model that failed, it was at most 0.15. Therefore, the transitions that passed were all-or-none across items. The variant without the band passed in 31 of the 36 open models, and was inconsistent with the ignition verdict in 6. In 29 of these 31 models, the first layer that satisfied the variant was located within the band, with a median relative depth of 0.66. At the last position, the conditions for width and drop were met in 21 models, and in the complete hidden state at the name position, these conditions were met in 26 models.
	
	\paragraph{Amplification.} The gain along J-lens directions is 0.8 to 3.8 times the gain along the output directions of the preceding layer's MLP neurons, and more than 100 times in both versions of Gemma 4 31B.
	
	\paragraph{Directed modulation.}
	
	The interval of \cond{think} minus \cond{none} is above zero in all 36 open models and GPT-2 small. GPT-2 small fails on \cond{think} minus \cond{mention}. If only top-1 hits are counted, the number of passing models decreases from 14 to 13, with changes in the verdicts of three instruction-tuned Granite models. Of the 14 models that passed, 10 had a p-value < 0.05 for \cond{think} vs \cond{mention} in the cross-category sign test.
	
	\paragraph{Verbal report and occupancy.} Five instruction-tuned models had no usable categories. Among the remaining 31 open models, the median success rate of swapping along J-lens directions was 36\% for $\lambda = 1$, 73\% for $\lambda = 2$, and 80\% for $\lambda = 4$. Logit-lens directions achieved 28\%, 80\%, and 87\% respectively, while simply removing $y_a$ never succeeded. GPT-2 small achieved 44\%, 72\%, and 76\% respectively with J-lens directions. Both versions of Gemma 4 31B, with either direction, have a maximum success rate of only 2\% at every $\lambda$. Occupancy ranges from 0 to 17, with a median of 4.75, and 2 for GPT-2 small. In all 10 models of Gemma 3 and Gemma 4, occupancy does not exceed 1, regardless of whether they meet the workspace criterion.

	\section{Details of the Substitution Test}\label{app:subst}
	
	\begin{table}[t]
		\centering
		\small
		\begin{tabular}{@{}p{0.27\columnwidth}p{0.66\columnwidth}@{}}
			\toprule
			Transformation & Strengths \\
			\midrule
			Quantization & nearest rounding and GPTQ, 8, 6, 4 and 3 bits \\
			Weight pruning & Wanda, 10, 20, 30, 40 and 50\% of weights \\
			Layer removal & 5, 10 and 20\% of layers, at least one \\
			Distillation & Llama 3.1 8B to Llama 3.2 3B and 1B, Llama 3.1 8B to Minitron 4B in width and in depth, Mistral NeMo 12B to Minitron 8B \\
			Transcoders & MLP blocks of 1, 2, 4 and 8 layers of Gemma 3 \\
			\bottomrule
		\end{tabular}
		\caption{Transformations of the substitution test, from weak to strong within each row. The first two rows perturb weights and the last three remove or rebuild part of the computation.}
		\label{tab:transforms}
	\end{table}
	
	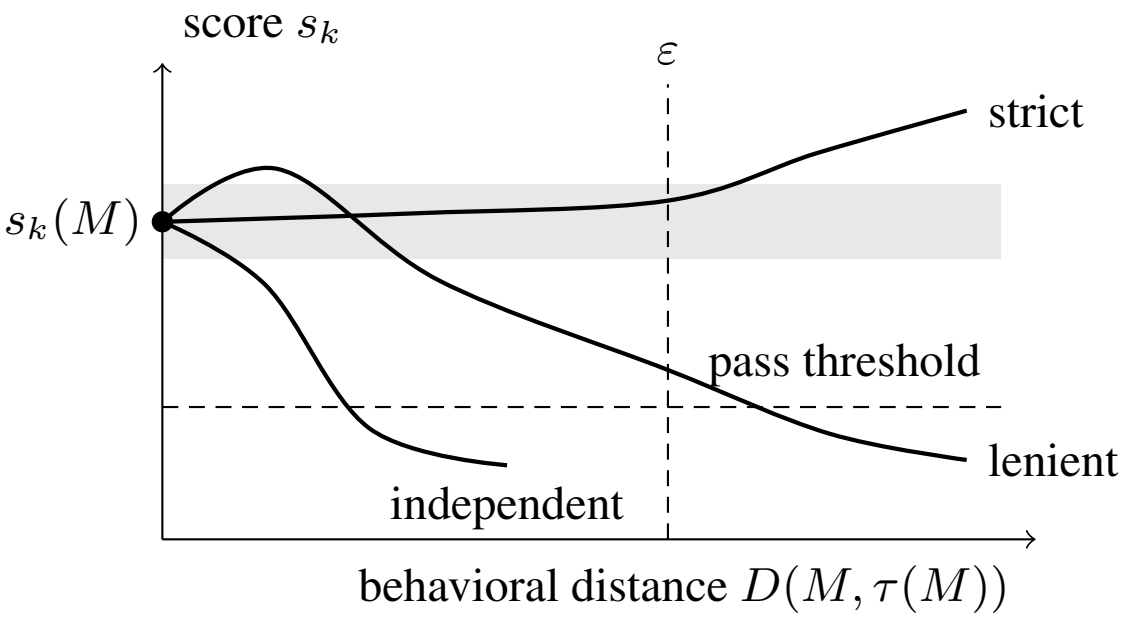
\begin{figure}[t]
		\centering
		\begin{tikzpicture}[x=0.76cm,y=0.7cm,font=\footnotesize]
			\fill[gray!18] (0,2.65) rectangle (7.3,3.35);
			\draw[->] (0,0) -- (7.6,0) node[below left=1pt] {behavioral distance $D(M,\tau(M))$};
			\draw[->] (0,0) -- (0,4.5) node[above right=0pt] {score $s_k$};
			\draw[densely dashed] (0,1.25) -- (7.3,1.25) node[above left=0pt] {pass threshold};
			\draw[densely dashed] (4.4,0) -- (4.4,4.3) node[above] {$\varepsilon$};
			\draw[thick] plot[smooth, tension=0.6] coordinates {(0,3) (2.2,3.08) (4.4,3.2) (5.7,3.65) (7.0,4.05)} node[right] {strict};
			\draw[thick] plot[smooth, tension=0.6] coordinates {(0,3) (1.0,3.5) (2.4,2.45) (4.4,1.6) (5.8,1.0) (7.0,0.75)} node[right] {lenient};
			\draw[thick] plot[smooth, tension=0.6] coordinates {(0,3) (0.9,2.4) (1.8,1.05) (3.0,0.7)} node[below] {independent};
			\fill (0,3) circle (2pt) node[left] {$s_k(M)$};
		\end{tikzpicture}
		\caption{Dependence classes for one indicator and three hypothetical families of transformations, each shown in order of strength. The gray band is the precision of the original score, and transformations left of the tolerance $\varepsilon$ preserve behavior. Within the tolerance the strict family stays in the band, the lenient family leaves the band without crossing the pass threshold and the independent family crosses it.}
		\label{fig:schema}
	\end{figure}
	
	\begin{table}[t]
		\centering
		\footnotesize
		\setlength{\tabcolsep}{3.5pt}
		\begin{tabular}{@{}lrrrrr@{}}
			\toprule
			Transformation & $N$ & Min & Median & Max & Within \\
			\midrule
			GPTQ, 8 bits & 10 & 0.008 & 0.011 & 0.18 & 10 \\
			Rounding, 8 bits & 10 & 0.011 & 0.015 & 0.18 & 10 \\
			GPTQ, 6 bits & 10 & 0.053 & 0.067 & 0.34 & 10 \\
			Rounding, 6 bits & 10 & 0.083 & 0.14 & 0.41 & 10 \\
			GPTQ, 4 bits & 10 & 1.00 & 1.00 & 1.00 & 10 \\
			Rounding, 4 bits & 10 & 1.20 & 2.00 & 2.85 & 0 \\
			GPTQ, 3 bits & 10 & 2.75 & 5.21 & 7.00 & 0 \\
			Rounding, 3 bits & 10 & 5.76 & 10.4 & 68.1 & 0 \\
			Wanda, 10\% & 10 & 0.034 & 0.056 & 0.25 & 10 \\
			Wanda, 20\% & 10 & 0.24 & 0.36 & 0.68 & 10 \\
			Wanda, 30\% & 10 & 0.84 & 1.17 & 1.82 & 1 \\
			Wanda, 40\% & 10 & 2.07 & 2.82 & 4.48 & 0 \\
			Wanda, 50\% & 10 & 3.89 & 7.09 & 10.3 & 0 \\
			Layer removal, 5\% & 10 & 1.41 & 3.18 & 19.7 & 0 \\
			Layer removal, 10\% & 10 & 3.61 & 10.1 & 49.4 & 0 \\
			Layer removal, 20\% & 10 & 8.63 & 33.8 & 141.9 & 0 \\
			Transcoders, 1 layer & 2 & 0.18 & 0.22 & 0.27 & 2 \\
			Transcoders, 8 layers & 1 & 26.6 & 26.6 & 26.6 & 0 \\
			Distillation & 5 & 4.05 & 6.10 & 8.25 & 0 \\
			\bottomrule
		\end{tabular}
		\caption{Behavioral distance of each transformation in units of the deployment level of its model, over the $N$ transformed models with a valid lens. Within is the number of them that lie within the deployment level, which 4-bit GPTQ defines.}
		\label{tab:distances}
	\end{table}
	
	\begin{table}[t]
		\centering
		\footnotesize
		\setlength{\tabcolsep}{5pt}
		\begin{tabular}{@{}lrrr@{}}
			\toprule
			Score & Median & Max & Material \\
			\midrule
			Band excess & 3.66 & 54.14 & 11 \\
			Ign., band width & 0.35 & 1.02 & 1 \\
			Ign., drop of the width & 0.34 & 6.77 & 3 \\
			Amp., band ratio & 0.07 & 0.15 & 0 \\
			Amp., ratio to outside & 0.30 & 1.89 & 3 \\
			Mod., \cond{think} $-$ \cond{mention} & 0.10 & 0.23 & 0 \\
			Mod., \cond{think} $-$ \cond{none} & 0.04 & 0.14 & 0 \\
			\bottomrule
		\end{tabular}
		\caption{Largest change of each score under the two 8-bit quantizations of a model, divided by the half-width of its bootstrap interval. Median and Max are taken over the ten models. Material is the number of the 20 quantized models that change the score materially. Ign.\ is ignition, Amp.\ is amplification and Mod.\ is directed modulation.}
		\label{tab:precision}
	\end{table}
	
	\begin{table*}[t]
		\centering
		\footnotesize
		\setlength{\tabcolsep}{2.5pt}
		\begin{tabular}{@{}llcrrrcccccccccccr@{}}
			\toprule
			& & & & & & \multicolumn{5}{c}{Classes with the half-width} & \multicolumn{5}{c}{Classes with the second estimate} & \\
			\cmidrule(lr){7-11}\cmidrule(lr){12-16}
			Model & Version & Meets & $\varepsilon_{\mathrm{num}}$ & $\varepsilon_{\mathrm{dep}}$ & $n$ & Band & Ign. & Amp. & Mod. & All & Band & Ign. & Amp. & Mod. & All & $\varepsilon_{\mathrm{sep}}$ \\
			\midrule
			Gemma 4 31B & base & yes & 0.0005 & 0.044 & 7 & L & L & L & S & L & L & L & L & S & L & 0.87 \\
			Gemma 4 31B & inst. & no & 0.1470 & 0.670 & 7 & L & L & L & S & L & S & L & L & S & L & 2.35 \\
			Gemma 3 12B & base & yes & 0.0003 & 0.068 & 9 & L & L & S & L & L & L & L & S & L & L & 0.48 \\
			Gemma 3 12B & inst. & no & 0.0008 & 0.150 & 8 & I & L & L & S & L & S & L & L & S & L & 1.84 \\
			Mistral NeMo 12B & base & no & 0.0003 & 0.054 & 7 & L & L & L & S & L & S & S & S & S & S & 0.28 \\
			Mistral NeMo 12B & inst. & no & 0.0004 & 0.056 & 7 & L & L & L & S & L & L & L & L & S & L & $\infty$ \\
			Llama 3.2 3B & base & no & 0.0002 & 0.058 & 7 & L & L & S & S & L & L & L & S & S & L & $\infty$ \\
			Llama 3.2 3B & inst. & no & 0.0002 & 0.045 & 7 & L & L & L & S & L & L & L & L & S & L & $\infty$ \\
			Granite 4.1 3B & base & no & 0.0004 & 0.084 & 7 & L & L & L & S & L & L & L & L & S & L & $\infty$ \\
			Granite 4.1 3B & inst. & no & 0.0008 & 0.170 & 7 & L & L & S & L & L & L & L & S & L & L & $\infty$ \\
			Llama 3.1 8B & base & no & 0.0002 & 0.073 & 0 & U & U & U & U & U & U & U & U & U & U & $\infty$ \\
			\bottomrule
		\end{tabular}
		\caption{Tolerances and dependence classes of each model at the deployment level, for all kinds of transformation pooled. Meets says whether the original model meets the workspace criterion, and $n$ is the number of transformed models within $\varepsilon_{\mathrm{dep}}$. The first set of classes judges a material change by the bootstrap half-width, as in Definition~\ref{def:classes}, and the second by the larger of the half-width and the largest change under 8-bit quantization. S is strictly dependent, L leniently dependent, I independent and U undetermined. Ign.\ is ignition, Amp.\ is amplification, Mod.\ is directed modulation and All is the workspace criterion. The last column is the separation tolerance of the workspace criterion.}
		\label{tab:permodel}
	\end{table*}
	
	\begin{proof}[Proof of Proposition~\ref{prop:order}]
		(a) If $\mathcal{T}_\varepsilon(M)$ is empty, only (i) applies. Otherwise (ii) holds when some member flips the verdict materially, (iii) when no member does so but some member changes the score materially, and (iv) when no member changes the score materially. A material flip requires a material change of some component, so these cases exclude one another, and they cover all possibilities. (b) The set $\mathcal{T}_\varepsilon(M)$ is contained in $\mathcal{T}'_{\varepsilon'}(M)$. A nonempty set therefore stays nonempty, and every member that witnesses (ii) or a material change under $(\mathcal{T}, \varepsilon)$ is still present under $(\mathcal{T}', \varepsilon')$, so the class cannot move down the order.
	\end{proof}
	
	\paragraph{Interpretation of behavioral distance.} Behavioral distance has a straightforward interpretation. When sampling the output of $n$ tokens from each of the two models, according to the chain rule, the divergences at the $n$ positions can be added together. When $D$ is the average distance per position, Pinsker's inequality limits the total variation distance between the two output distributions to within $\sqrt{nD/2}$ \citep{cover2006elements}. Therefore, for any experiment based on $n$ output tokens, the difference between the two models in the probability of reaching any conclusion does not exceed this bound. Two models with a distance much smaller than $1/n$ appear alike in all such experiments.
	
	\paragraph{Transformations with invalid lenses.} Five transformed models did not satisfy the validity condition in Section~\ref{sec:jlens} and were therefore excluded. These are the transcoder replacements of 2 and 4 layers in the base version of Gemma 3 12B, and the transcoder replacements of 2, 4, and 8 layers in its instruction-tuned version. The median cosine similarity of their two half-lenses over the band ranges from 0.57 to 0.81, below the required 0.90. The remaining 168 transformed models all achieve at least 0.92.
	
	\paragraph{Tolerances of Gemma 4 31B.} At the WikiText positions used for behavioral distance, the loss of the instruction-tuned version of Gemma 4 31B is 7.9 nats per token, compared to 2.1 for its base version and a maximum of 2.8 for the other nine models. At these positions, it differs in 8\% of top predictions when running with bfloat16 and float32, while other models differ by a maximum of only 1.3\%. The distance between the two runs is 0.15 at these positions and 0.00004 at the prompt positions. Therefore, both tolerances of this model are determined by the text it predicts poorly. Its deployment level is 4 to 15 times that of other models.
	
	\paragraph{Instruction-tuned Gemma 3 12B band.} The second estimate fails to determine the situation for the instruction-tuned Gemma 3 12B because it treats 8-bit quantization as unchanged, while two of the three flips occur under 8-bit quantization. This model has an excess of 0.047 against a threshold of 0.05. Within its deployment level, the excess varies between 0.020 and 0.124 and does not change with behavioral distance. Its 8-bit GPTQ version's behavior changed by 0.002, with an excess of 0.124, while its 4-bit GPTQ version's behavior changed 85 times as much, with an excess of 0.027. Our measurements could not distinguish whether this change came from the model or from the lens fitting, so we treated the band verdict of this model as unresolved.
	
	\paragraph{Non-material flips.} Of the 75 flips, 8 were non-material. Five of these were flips of directed modulation, and the other three were flips of the workspace criterion caused by them. These occurred in the base Gemma 4 31B under 30\% and 40\% Wanda, in its instruction-tuned version after removing 20\% of the layers, and in the instruction-tuned Mistral NeMo 12B under 6-bit rounding and after removing 5\% of the layers. Only the flip under 6-bit rounding was within the deployment level and only involved directed modulation.

\end{document}